%% file: main.tex
\pdfoutput=1

\documentclass[a4paper,fleqn]{cas-dc}

\usepackage[authoryear]{natbib}
\usepackage{bm}
\usepackage{url}
\usepackage{microtype}
\usepackage{placeins}

\hypersetup{
  colorlinks=true,
  linkcolor=blue!60!black,
  citecolor=blue!60!black,
  urlcolor=blue!60!black
}

\begin{document}
\let\WriteBookmarks\relax
\let\printorcid\relax
\def\floatpagepagefraction{1}
\def\textpagefraction{.001}

\setlength{\mathindent}{0pt}
\setlength{\abovedisplayskip}{6.5pt plus 2.0pt minus 1.5pt}
\setlength{\belowdisplayskip}{6.5pt plus 2.0pt minus 1.5pt}
\setlength{\abovedisplayshortskip}{4.0pt plus 1.5pt minus 1.0pt}
\setlength{\belowdisplayshortskip}{5.5pt plus 1.5pt minus 1.0pt}
\setlength{\jot}{4.5pt}

\input{sections/00_frontmatter}

\input{sections/01_introduction}

\input{sections/02_related_work}

\input{sections/03_methodology}

\input{sections/04_experiments}

\input{sections/05_discussion}

\input{sections/06_conclusion}

\FloatBarrier


\bibliographystyle{cas-model2-names}
\bibliography{references}

\end{document}

%% file: sections/00_frontmatter.tex

\shorttitle{SAR-2DGS for Multi-View SAR 3D Surface Reconstruction}
\shortauthors{H. Xu et~al.}

\title[mode = title]{SAR-2DGS: Resolution-Decoupled 2D Gaussian Surfel Splatting for Explicit 3D Surface Reconstruction from Multi-View SAR Images}

\author[1]{Hanhong Xu}

\author[1]{Yuqing Lin}
\cormark[1]
\ead{linyuqing@tongji.edu.cn}

\author[2]{Xiaolan Qiu}
\author[1]{Rongyan Li}
\author[1]{Hong Chen}

\affiliation[1]{organization={College of Electronic and Information Engineering, Tongji University},
                city={Shanghai},
                postcode={201804},
                country={China}}

\affiliation[2]{organization={National Key Laboratory of Microwave Imaging Technology, Aerospace Information Research Institute, Chinese Academy of Sciences},
                city={Beijing},
                postcode={100190},
                country={China}}

\cortext[1]{Corresponding author.}

\begin{abstract}
Synthetic aperture radar (SAR) provides reliable all-day, all-weather Earth observations, and reconstructing 3D target shapes from 2D SAR images is important for target interpretation. Beyond traditional coherent techniques such as SAR tomography (TomoSAR), pioneering differentiable rendering methods, including DSR and SAR-GS, have opened an effective path for multi-view SAR target reconstruction. Even so, fixed mesh connectivity restricts DSR on slender structures, whereas volumetric 3D Gaussians in SAR-GS yield discrete scatterer point clouds rather than explicit surface meshes. Because high-frequency radar echoes from target exteriors arise primarily from locally planar facets under parallel radar-ray illumination, we propose SAR-2DGS for explicit 3D surface reconstruction from multi-view SAR images. Specifically, we couple oriented planar 2D Gaussian surfels with exact radar-ray intersection and the mapping and projection algorithm (MPA) to model foreshortening, layover, and shadow occlusion, and apply orthographic depth fusion to extract closed triangle meshes. In addition, we introduce an analytic pixel-integrated Gaussian kernel to define spatial resolution independently of surfel size, matching the physical resolution mechanism of real SAR systems. Forward simulations on canonical cuboids and complex targets across resolutions verify the imaging accuracy of our renderer. On five simulated vehicle targets, SAR-2DGS reconstructs cleaner 3D meshes than both baselines, reducing average Chamfer distance by $70.3\%$ over DSR and $30.2\%$ over SAR-GS (to $5.80$~cm) and reaching a surface $\mathrm{F1}$-score of $94.79\%$, while running $4.3$ times faster than SAR-GS. On measured MSTAR T-72 data supervised by segmented target and shadow maps, our method recovers clearer 3D target structures, including a more distinct circular turret and protruding gun barrel, than Extended-DSR and SAR-GS.
\end{abstract}

\begin{keywords}
Synthetic aperture radar (SAR) \sep
SAR 3D target reconstruction \sep
2D Gaussian Splatting (2DGS) \sep
Mapping and projection algorithm (MPA)
\end{keywords}

\maketitle

%% file: sections/01_introduction.tex

\section{Introduction}
\label{sec:intro}

Synthetic aperture radar (SAR) is widely used in Earth observation because active microwave sensing operates regardless of daylight and weather conditions \citep{wiley1985synthetic,moreira2013tutorial,reigber2013highresolution}. Despite this advantage, interpreting 2D SAR images remains challenging \citep{zhu2021deeplearningSAR}. Unlike optical cameras that follow perspective projection, a side-looking SAR system resolves cross-track positions by round-trip slant range \citep{cheney2001tutorial}. As a result, elevated structures fold toward the near range as layover, regions blocked from the radar beam cast dark ground shadows, and backscattering intensity changes noticeably with viewing azimuth and incidence angle \citep{stilla2003building}. Reconstructing explicit 3D target geometry from multi-view 2D SAR images is therefore valuable for resolving projection ambiguities, understanding scattering structures, and supporting target recognition \citep{fu2022dsr}.

Traditional 3D SAR reconstruction methods rely mainly on coherent phase measurements across multiple passes or antenna arrays, such as interferometric SAR (InSAR) \citep{bamler1998interferometry,rosen2000interferometry,hu2022array_insar} and SAR tomography (TomoSAR) \citep{reigber2000tomography,zhu2010tomography,jiao2020urban_tomosar}. While effective for terrain mapping and urban elevation profiling, TomoSAR and array InSAR typically require multi-orbit baselines or multi-channel hardware with accurate phase calibration \citep{fu2022dsr}, and usually produce sparse 3D scatterers rather than continuous target surfaces. In many practical multi-aspect scenarios, such as airborne spotlight observations of ground vehicles \citep{keydel1996mstar}, available datasets provide only non-coherent amplitude or intensity images from multiple viewing angles. Data-driven neural networks have been explored to infer 3D shapes from 2D SAR images, but paired 3D ground truth for SAR targets is scarce and learned mappings often struggle to generalize across viewing geometries \citep{zhu2021deeplearningSAR}. Recently, differentiable SAR rendering has emerged as a promising physics-informed alternative \citep{fu2022dsr,fu2023extension,lei2024sarnerf,sargs2025,liu2026sar3dgs}. By formulating forward SAR imaging as a differentiable process, these methods optimize a 3D representation directly from multi-view SAR images without requiring 3D training datasets.

\begin{figure*}[t]
    \centering
    \includegraphics[width=0.95\textwidth]{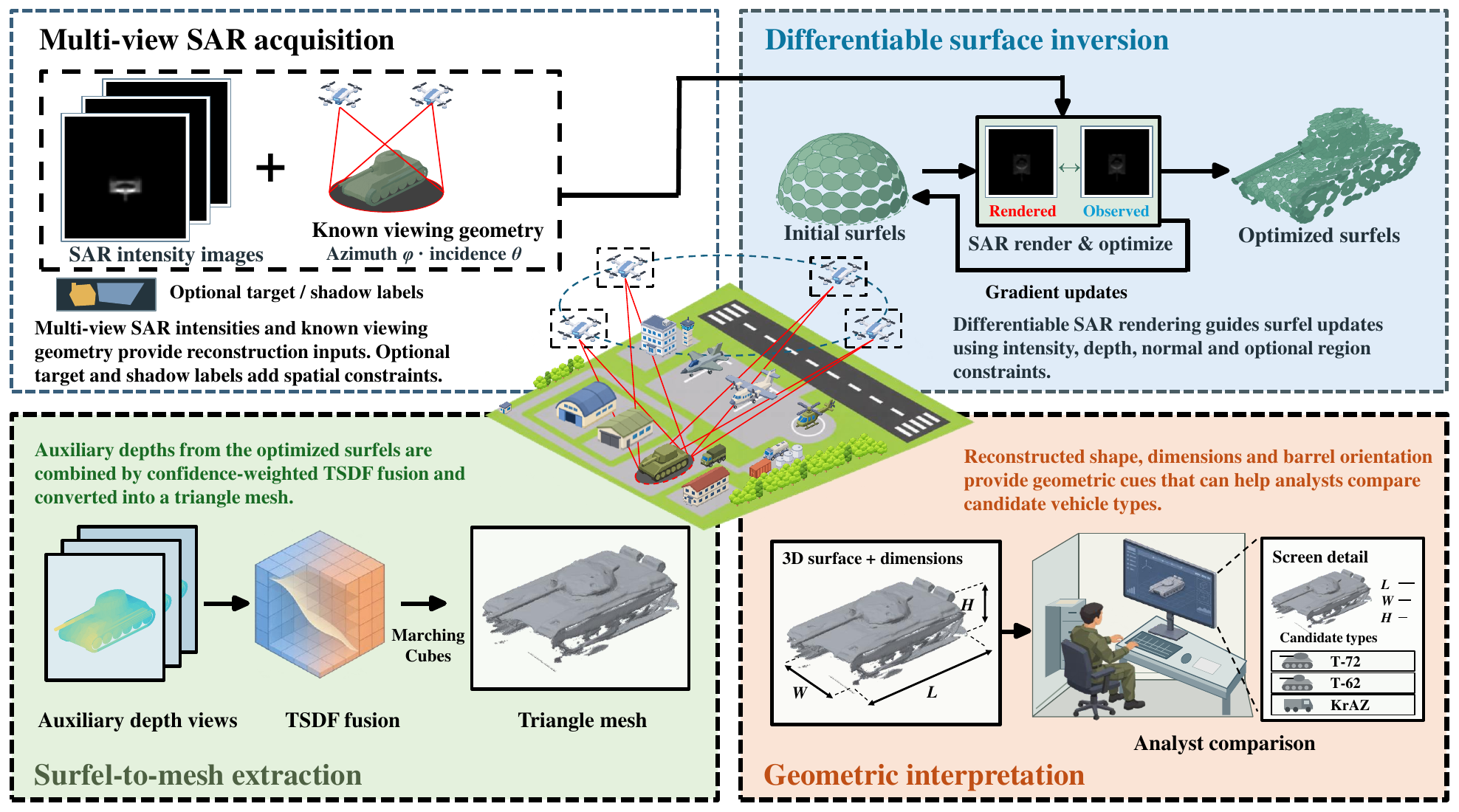}
    \caption{Overview of multi-view SAR 3D target surface reconstruction and interpretation with SAR-2DGS. Given multi-view SAR intensity images with known viewing geometry $(\theta, \varphi)$ and optional target--shadow labels, differentiable SAR rendering optimizes an initial surfel shell into surface-aligned 2D Gaussian surfels, from which confidence-weighted orthographic TSDF fusion extracts an explicit 3D triangle mesh for structural and dimensional analysis.}
    \label{fig:overview}
\end{figure*}

Despite notable progress, existing explicit differentiable SAR reconstruction methods still face two practical challenges when detailed 3D surface meshes are needed. The first challenge is balancing topological flexibility with SAR surface scattering consistency. As pioneering studies in differentiable SAR rendering, the Differentiable SAR Renderer (DSR) \citep{fu2022dsr} and Extended-DSR \citep{fu2023extension} integrated the mapping and projection algorithm (MPA) \citep{xu2006mapping} with soft mesh rasterization, demonstrating that 3D target meshes can be recovered from multi-view SAR images and shadows. Although deforming a spherical template mesh directly yields a closed surface, shared vertices and smoothness regularizers restrict large local deformations, making it difficult to capture sharp structural steps or slender protruding parts such as gun barrels. More recently, SAR-GS \citep{sargs2025} pioneered the integration of 3D Gaussian Splatting (3DGS) \citep{kerbl2023gaussians} with MPA, removing fixed mesh topology and achieving fast, flexible scatterer optimization and high-fidelity novel-view rendering. Because volumetric 3D Gaussians model targets as discrete ellipsoidal scattering centers without a consistent local tangent plane across viewing directions \citep{huang2024gaussians}, however, SAR-GS outputs discrete scatterer point clouds rather than explicit surface meshes, and converting sparse or volumetric scatterer clouds into meshes via Screened Poisson reconstruction \citep{kazhdan2013screened} can leave surface unevenness or small gaps. The second challenge lies in spatial resolution modeling. In physical SAR systems, azimuth and slant-range resolutions are determined by synthetic aperture length and signal bandwidth rather than the size of scene primitives. Existing differentiable renderers usually tie image-plane blurring to soft-rasterization smoothing \citep{fu2022dsr} or projected Gaussian footprints \citep{sargs2025,liu2026sar3dgs}, coupling radar spatial resolution with primitive scale rather than controlling it explicitly.

Under high-frequency side-looking radar illumination, metallic vehicle exteriors behave primarily as locally planar scattering facets that intercept incident rays, cast occlusion shadows, and accumulate echoes along iso-range layover contours. Meanwhile, recent advances in 2D Gaussian Splatting (2DGS) \citep{huang2024gaussians} and Gaussian Surfels \citep{dai2024surfels} showed that flattening 3D ellipsoids into oriented planar 2D disks enables exact ray--plane intersection and view-consistent surface recovery. Motivated by this physical correspondence, we propose SAR-2DGS for differentiable SAR rendering and multi-view 3D surface reconstruction (Fig.~\ref{fig:overview}). Our forward renderer couples oriented planar 2D Gaussian surfels with MPA \citep{xu2006mapping}: parallel radar rays first intersect planar surfels on the projection plane to evaluate microwave occlusion and cast shadows, and visible backscattered energy is then accumulated onto the azimuth--slant-range imaging plane. An analytic pixel-integrated two-axis Gaussian kernel is further introduced in the mapping stage to define azimuth and slant-range spatial resolution independently of surfel size and pixel spacing. For 3D reconstruction from simulated intensity images, the scale ambiguity between scattering amplitude and surfel opacity is resolved via coverage-detached depth regularization and opacity--scattering priors, followed by multi-view orthographic depth fusion \citep{curless1996volumetric,lorensen1987marching} to extract explicit triangle meshes. For measured MSTAR images acquired at large incidence angles with severe speckle and clutter, joint target-illumination and ground-shadow supervision \citep{fu2023extension} is incorporated on the same surfel representation together with geometric priors.

Extensive forward-rendering tests on canonical cuboids and complex targets, multi-view 3D reconstruction benchmarks and ablations on five simulated vehicles, and real-data experiments on measured MSTAR T-72 imagery confirm both the physical fidelity of the proposed renderer and its clear advantages in 3D surface accuracy and structural completeness. The main contributions of this paper are summarized as follows:
\begin{enumerate}
    \item \textbf{Ray--Surfel Differentiable SAR Rendering Framework:} A topology-free 3D SAR surface reconstruction framework, SAR-2DGS, is proposed by coupling oriented planar 2D Gaussian surfels with exact parallel radar-ray intersection and dual-plane MPA projection, physically modeling foreshortening, iso-range layover superposition, and microwave ray occlusion for explicit triangle mesh recovery.
    \item \textbf{Decoupled Two-Axis SAR Spatial Resolution Kernel:} An analytic pixel-integrated two-axis Gaussian point-spread function is formulated within azimuth--slant-range energy mapping, allowing physical radar spatial resolution governed by signal bandwidth and synthetic aperture to be controlled independently of surfel geometry and pixel spacing.
    \item \textbf{Physics-Guided Single-Stage SAR Surface Inversion:} A unified inverse optimization and orthographic depth-fusion pipeline is developed to resolve the multiplicative ambiguity between non-coherent backscattering and ray opacity under intensity supervision, while supporting joint illumination--shadow constraints on speckled field SAR observations.
\end{enumerate}

The rest of this paper is organized as follows. Section~\ref{sec:related} reviews related work on SAR simulation, differentiable SAR reconstruction, and surface-oriented Gaussian splatting. Section~\ref{sec:method} describes the SAR-2DGS forward renderer, inverse optimization, and mesh extraction pipeline. Section~\ref{sec:experiments} presents forward rendering validations, simulated reconstructions, ablation studies, and real MSTAR experiments. Section~\ref{sec:discussion} discusses representational trade-offs and limitations, and Section~\ref{sec:conclusion} concludes the paper.

%% file: sections/02_related_work.tex

\section{Related Work}
\label{sec:related}

\subsection{Physics-Based and Geometric SAR Image Simulation}
\label{sec:related_sim}

Forward SAR simulation aims to generate radar backscattering images from known 3D target models and sensor parameters, linking 3D target geometry with 2D SAR observations \citep{balz2015simulators}. Existing simulators can be broadly grouped into echo-level electromagnetic solvers and image-domain geometric simulators \citep{liu2026sar3dgs}. Echo-level solvers model wave propagation, raw phase histories \citep{qiu2010bistatic_sim}, or shooting-and-bouncing rays to synthesize SAR signals with high electromagnetic fidelity, though they require detailed material parameters and high computation time.

Image-domain geometric simulators instead compute visibility and slant-range energy accumulation directly from 3D facet models. Notably, \citet{xu2006mapping} proposed the Mapping and Projection Algorithm (MPA), which evaluates ray visibility and shadowing on an orthographic projection plane perpendicular to the radar line of sight before accumulating scattered energy on the azimuth--slant-range imaging plane. Later ray-tracing and differentiable simulation studies, such as RaySAR \citep{auer2010raytracing}, effective-view facet tracers \citep{wu2022effectiveview}, and scattering-to-geometry simulators \citep{liu2026strong_scattering_sim}, further analyzed multi-bounce reflections, strong scattering centers, and layover--shadow patterns on buildings and vehicles \citep{balz2015simulators}. Because classical MPA and ray-tracing pipelines rely on discrete facet culling and hard range-bin assignment, they are non-differentiable with respect to 3D geometry and cannot be directly inverted by gradient descent. Our renderer builds on dual-plane MPA geometry \citep{xu2006mapping} while replacing discrete facet binning with analytically differentiable ray--surfel intersections and pixel-integrated spatial resolution filtering.

\subsection{3D Target Reconstruction via Differentiable SAR Rendering}
\label{sec:related_diffsar}

Traditional 3D SAR reconstruction methods rely primarily on interferometric, array-InSAR, and tomographic processing \citep{graham1974interferometer,zebker1986topographic,bamler1998interferometry,rosen2000interferometry,reigber2000tomography,zhu2010tomography,jiao2020urban_tomosar,hu2022array_insar,lin2024multipath}. While TomoSAR and array InSAR resolve layover scatterers along elevation, many practical multi-view collections lack coherent multi-pass baselines and provide only non-coherent 2D images \citep{fu2022dsr}. Motivated by differentiable rendering in computer graphics \citep{liu2019softrasterizer}, recent studies have connected forward SAR imaging with gradient-based 3D reconstruction across three main representations.

The first group optimizes explicit triangle meshes. In a seminal study, \citet{fu2022dsr} proposed DSR by reformulating MPA projection and mapping with differentiable probability maps, enabling joint optimization of vertex positions and facet scattering values from multi-view SAR images and silhouettes. To address strong speckle and scattering variations in real ground-target data, \citet{fu2023extension} further proposed Extended-DSR, insightfully modeling both illumination maps and cast ground shadows to reconstruct 3D vehicles from MSTAR images. Subsequent mesh- and ray-based studies have also explored neural shading \citep{wilmanski2024differentiable}, multi-view surface refinement \citep{barbier2025inverse_rendering}, and differentiable ray tracing \citep{wei2026sardrt}. While mesh-based methods directly maintain closed surfaces, deforming a fixed-connectivity template couples neighboring vertices through shared edges and smoothness regularizers, which makes it harder to recover slender protruding parts or sharp recessed steps.

The second group adapts neural implicit fields \citep{mildenhall2020nerf} to SAR imaging. \citet{lei2024sarnerf} proposed SAR-NeRF to model continuous volume attenuation and backscattering within MPA ray geometry, showing strong multi-view image fitting and view synthesis capability, and \citet{ehret2024radarfields} introduced Radar Fields for spaceborne SAR data. Implicit neural fields avoid fixed mesh connectivity, though querying multi-layer perceptrons densely along radar rays requires long training times and does not directly provide sharp surface boundaries for mesh extraction.

The third group builds on explicit Gaussian splatting \citep{kerbl2023gaussians}. \citet{sargs2025} pioneered SAR-GS by combining 3D Gaussian primitives with dual-plane MPA projection, substantially accelerating training and achieving flexible 3D point-cloud reconstruction on simulated and MSTAR targets. In related studies, \citet{liu2026sar3dgs} introduced spherical-harmonic scattering into 3DGS for novel-view SAR generation, and \citet{zhang2026sar3dgs} also applied 3DGS to SAR view synthesis and point-cloud recovery. While 3D Gaussians allow topology-free optimization, volumetric ellipsoids present different cross-sections across viewing angles rather than a consistent thin surface, producing discrete scatterer point clouds rather than explicit surface meshes. We also note a concurrent conference paper by \citet{qu2026sar2dgs} that applies 2D Gaussians to SAR point-cloud reconstruction; instead of splatting primitive footprints onto pixels to output point clouds, our SAR-2DGS decouples radar spatial resolution from surfel size via a pixel-integrated PSF kernel and extracts explicit 3D triangle meshes through orthographic depth fusion.

\subsection{Surface-Oriented Gaussian Splatting and Resolution Filtering}
\label{sec:related_2dgs}

In optical 3D vision and remote sensing, 3DGS \citep{kerbl2023gaussians} has been widely used for scene modeling and view synthesis \citep{li2025ulsrgs,yao2026arsgaussian}, yet extracting clean surface meshes from 3D Gaussians remains nontrivial. Because affine surface splatting \citep{zwicker2001surface} evaluates view-dependent slices of a 3D ellipsoid, rendered depths are not strictly consistent across views. To obtain better surfaces without slow neural signed distance fields \citep{wang2021neus,yariv2021volsdf}, SuGaR \citep{guedon2024sugar} encouraged 3D Gaussians to align with surfaces prior to Poisson meshing, and Gaussian Opacity Fields \citep{yu2024gof} extracted level sets from opacity grids. More directly, 2DGS \citep{huang2024gaussians} and Gaussian Surfels \citep{dai2024surfels} replaced 3D ellipsoids with planar 2D Gaussian disks evaluated via exact ray--plane intersection, combining depth-distortion and normal-consistency regularizers with Truncated Signed Distance Function (TSDF) fusion \citep{curless1996volumetric,lorensen1987marching} for accurate mesh recovery, with subsequent extensions to sparse-view and large-scale scenes \citep{wu2025sparse2dgs,li2025ulsrgs}.

Meanwhile, optical splatting studies noted that tying image-space filtering solely to Gaussian scale can cause aliasing or scale bias when sampling rates change, motivating screen-space filters in Mip-Splatting \citep{yu2024mipsplatting} and pixel integration in Analytic-Splatting \citep{liang2024analytic} based on multi-scale anti-aliasing \citep{barron2021mipnerf}. Even so, optical 2DGS and camera-space filtering cannot be directly applied to SAR: side-looking range projection maps different heights into the same slant-range bin, radar spatial resolution is a physical two-axis impulse response independent of pixel spacing, and non-coherent radar reflectivity is unbounded above rather than restricted to $[0,1]$ color values. SAR-2DGS specifically addresses these SAR imaging properties to achieve resolution-controllable forward rendering and explicit 3D mesh reconstruction.

%% file: sections/03_methodology.tex

\section{Methodology}
\label{sec:method}

In this section, we present the proposed SAR-2DGS framework. We first outline the overall workflow in Section~\ref{sec:method_overview}. Section~\ref{sec:method_geom} then defines the dual-plane radar imaging geometry and the oriented 2D Gaussian surfel representation, followed by our resolution-decoupled differentiable SAR renderer in Section~\ref{sec:method_forward}. Section~\ref{sec:method_inv} describes the inverse optimization strategy for both simulated intensity images and measured spotlight SAR data, and Section~\ref{sec:method_tsdf} details 3D triangle mesh extraction. Table~\ref{tab:notations} summarizes the main mathematical notations.

\begin{figure*}[width=\textwidth,pos=!t]
    \centering
    \includegraphics[width=0.98\textwidth]{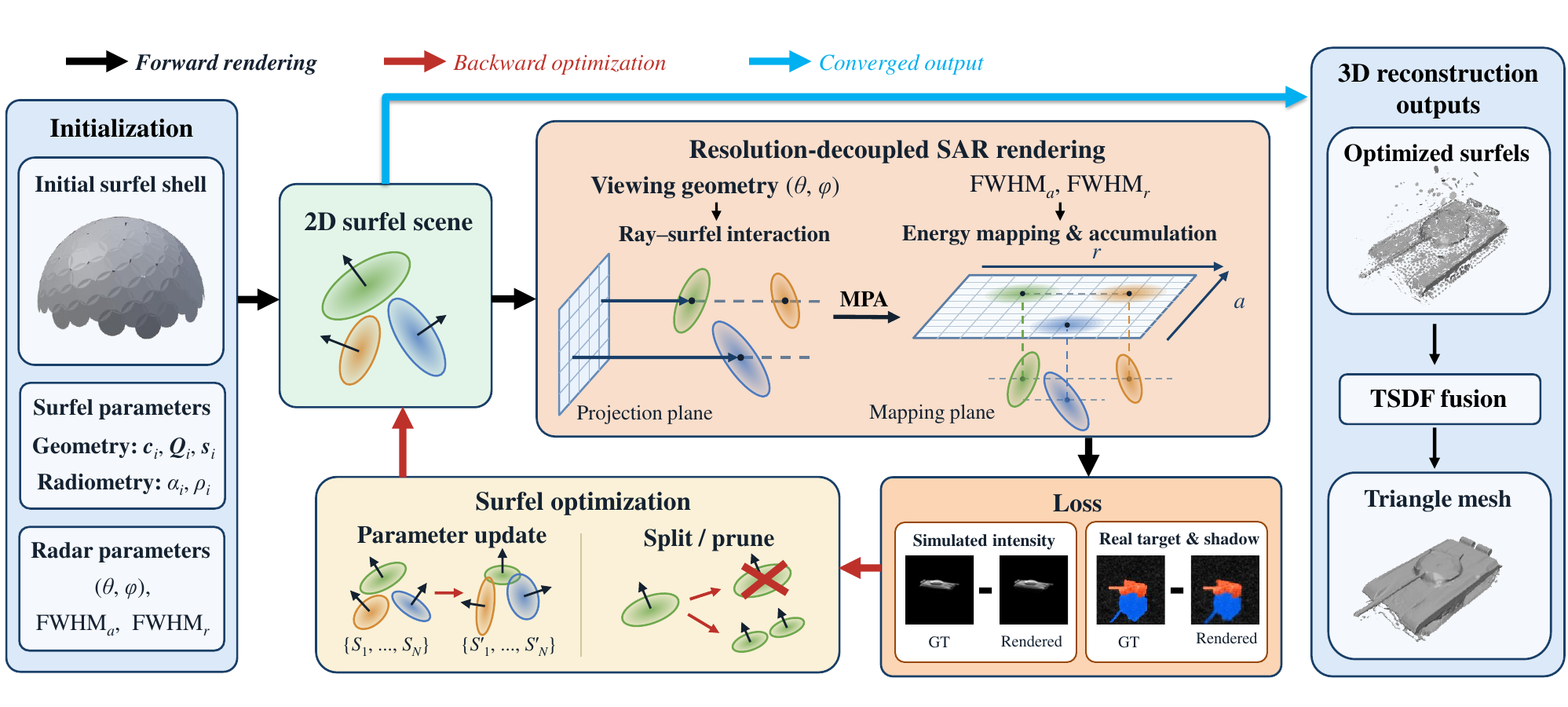}
    \caption{Overall workflow of SAR-2DGS. Starting from a CAD-free initial hemisphere of 2D surfels above $Y = 0$ and given radar parameters $(\theta, \varphi)$ and $(\mathrm{FWHM}_a, \mathrm{FWHM}_r)$, the forward renderer computes exact ray--surfel intersections on the projection plane and pixel-integrated energy accumulation on the mapping plane. Losses against simulated intensity images or real target--shadow masks drive gradient updates and adaptive surfel splitting and pruning, after which orthographic TSDF fusion extracts an explicit 3D triangle mesh.}
    \label{fig:workflow}
\end{figure*}

\input{tables/tab0_notations}

\subsection{Overall Framework}
\label{sec:method_overview}

Fig.~\ref{fig:workflow} illustrates the overall pipeline of SAR-2DGS. Given multi-view 2D SAR images acquired at known incidence and azimuth angles $(\theta, \varphi)$ with prescribed spatial resolutions ($\mathrm{FWHM}_a$, $\mathrm{FWHM}_r$), we initialize the target without any CAD prior as an upper hemisphere of $N$ oriented 2D Gaussian surfels $\{S_1, \dots, S_N\}$ above the ground plane $Y = 0$. Each surfel carries geometric parameters $(\bm{c}_i, \bm{Q}_i, \bm{s}_i)$ and radiometric parameters $(\alpha_i, \rho_i)$. During forward rendering, we transform the surfels into each view's local radar coordinate system under far-field dual-plane geometry. Parallel radar rays launched from the projection plane intersect the planar surfels to compute exact hit depths, occlusion-aware visibility weights, and ground-shadow transmittances. The visible backscattered energy is then mapped onto the azimuth--slant-range plane through an analytic pixel-integrated 2D Gaussian point-spread function (PSF).

During inverse reconstruction, we compute the loss between rendered outputs and reference observations either directly on intensity images for simulated data, or on differentiable target and shadow probability maps for speckled measured SAR chips. Because the entire forward pipeline is differentiable, gradients propagate back through both projection-plane visibility weights and slant-range PSF kernels to update the surfel parameters $\{S_1, \dots, S_N\} \to \{S_1', \dots, S_N'\}$. Together with geometric regularization, opacity and scattering priors, and adaptive surfel splitting and pruning, iterative optimization aligns the planar surfels onto the target surfaces. Finally, we render multi-view orthographic depth maps from the converged surfels and fuse them via Truncated Signed Distance Function (TSDF) integration to extract an explicit 3D triangle mesh.

\subsection{SAR Imaging Geometry and Oriented 2D Gaussian Surfel Representation}
\label{sec:method_geom}

\subsubsection{Coordinate Systems and Dual-Plane Radar Geometry}
\label{sec:method_mpa}

\begin{figure}[width=\columnwidth,pos=!t]
    \centering
    \includegraphics[width=0.96\columnwidth]{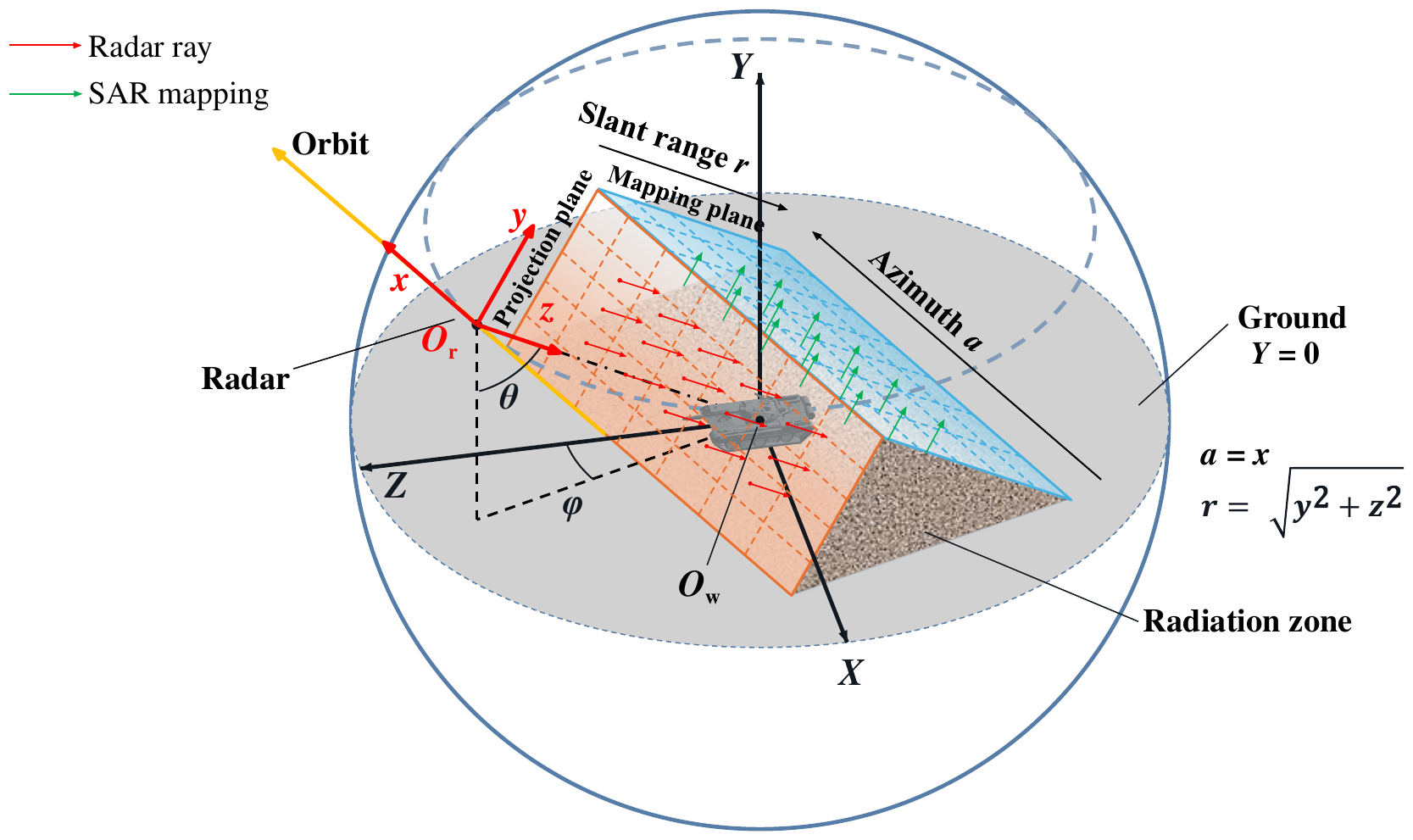}
    \caption{World coordinate system $O_{\mathrm{w}}\text{-}XYZ$, local radar coordinate system $O_{\mathrm{r}}\text{-}xyz$, and dual-plane MPA geometry under viewing angles $(\theta, \varphi)$. Parallel radar rays launch from the projection plane $O_{\mathrm{r}}\text{-}xy$ along $+z$, while visible echoes map onto the azimuth--slant-range mapping plane $(a, r)$.}
    \label{fig:coord_mpa}
\end{figure}

As shown in Fig.~\ref{fig:coord_mpa}, we place the target on the horizontal ground plane $Y = 0$ of a right-handed world coordinate system $O_{\mathrm{w}}\text{-}XYZ$, where $+Y$ points vertically upward. A side-looking SAR sensor illuminates the scene at incidence angle $\theta \in (0^\circ, 90^\circ)$ and azimuth angle $\varphi \in [0^\circ, 360^\circ)$ from a reference slant range $r_0$. In the dual-plane MPA geometry, we define a local radar coordinate system $O_{\mathrm{r}}\text{-}xyz$ centered at $O_{\mathrm{r}}$, where $+x$ aligns with the azimuth flight direction, $+z$ points along the incident radar line of sight (LOS), and $O_{\mathrm{r}}\text{-}xy$ forms the orthographic \emph{projection plane} perpendicular to the LOS. The rotation matrix $\bm{R}(\theta, \varphi) \in \mathrm{SO}(3)$ from $O_{\mathrm{w}}\text{-}XYZ$ to $O_{\mathrm{r}}\text{-}xyz$ is given by:
\begin{equation}
    {\setlength{\arraycolsep}{3.5pt}
    \bm{R}(\theta, \varphi) =
    \begin{bmatrix}
        -\cos\varphi & 0 & \sin\varphi \\
        -\cos\theta\sin\varphi & \sin\theta & -\cos\theta\cos\varphi \\
        -\sin\theta\sin\varphi & -\cos\theta & -\sin\theta\cos\varphi
    \end{bmatrix}},
    \label{eq:rot_mat}
\end{equation}
which transforms a world point $\bm{p}^{\mathrm{w}} = [X, Y, Z]^{\mathsf{T}} \in \mathbb{R}^3$ to radar coordinates $\bm{p}^{\mathrm{r}} = [x, y, z]^{\mathsf{T}} \in \mathbb{R}^3$ as:
\begin{equation}
    \bm{p}^{\mathrm{r}} = \bm{R}(\theta, \varphi)\,\bm{p}^{\mathrm{w}} + r_0 \bm{e}_z,
    \label{eq:radar_coord}
\end{equation}
where $\bm{e}_z = [0, 0, 1]^{\mathsf{T}}$. Under the far-field condition ($r_0$ much larger than target size), incident radar waves within the target region propagate as parallel rays along $+z$ from $O_{\mathrm{r}}\text{-}xy$. Backscattered echoes are resolved by round-trip slant distance on the \emph{mapping plane} $(a, r)$. Unless noted otherwise, we express the rendering equations below in $O_{\mathrm{r}}\text{-}xyz$.

\subsubsection{Oriented 2D Gaussian Surfel Primitive}
\label{sec:method_surfel}

\begin{figure*}[width=\textwidth,pos=!t]
    \centering
    \includegraphics[width=0.88\textwidth]{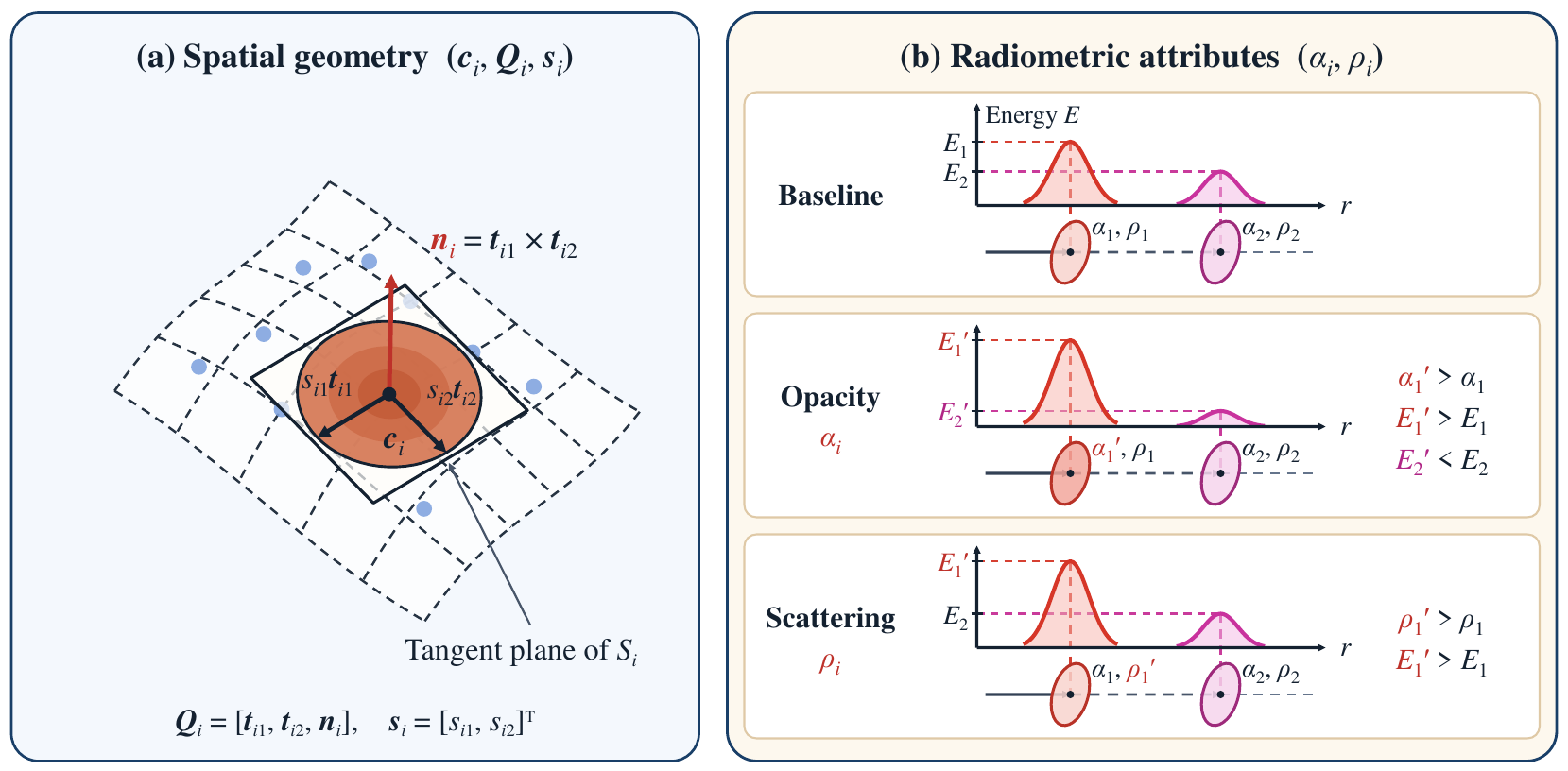}
    \caption{Parameterization of an oriented 2D Gaussian surfel $S_i$. (a)~Spatial geometry: each planar disk lies on a local tangent plane defined by center $\bm{c}_i$, orthonormal frame $\bm{Q}_i = [\bm{t}_{i1}, \bm{t}_{i2}, \bm{n}_i]$, and principal scales $\bm{s}_i = [s_{i1}, s_{i2}]^{\mathsf{T}}$. (b)~Radiometric attributes along a two-surfel radar ray: increasing front opacity ($\alpha_1' > \alpha_1$) raises front return energy $E_1'$ while attenuating rear return $E_2'$ via occlusion, whereas increasing backscattering ($\rho_1' > \rho_1$) scales $E_1'$ without altering rear return $E_2$.}
    \label{fig:surfel_param}
\end{figure*}

To model locally planar electromagnetic scattering facets with free topology and multi-view surface consistency, we represent the 3D target as a set of $N$ oriented planar 2D Gaussian surfels $\{S_i\}_{i=1}^{N}$, as shown in Fig.~\ref{fig:surfel_param}. Each surfel $S_i$ is parameterized by five learnable attribute groups:
\begin{equation}
    S_i = \bigl\{\bm{c}_i,\; \bm{Q}_i,\; \bm{s}_i,\; \alpha_i,\; \rho_i\bigr\}.
    \label{eq:surfel_params}
\end{equation}

As shown in Fig.~\ref{fig:surfel_param}(a), the geometry of $S_i$ consists of its 3D center $\bm{c}_i \in \mathbb{R}^3$, local orientation matrix $\bm{Q}_i = [\bm{t}_{i1},\, \bm{t}_{i2},\, \bm{n}_i] \in \mathrm{SO}(3)$ formed by two unit tangent vectors $\bm{t}_{i1}, \bm{t}_{i2} \in \mathbb{S}^2$ and the unit normal $\bm{n}_i = \bm{t}_{i1} \times \bm{t}_{i2} \in \mathbb{S}^2$, and tangent scale vector $\bm{s}_i = [s_{i1}, s_{i2}]^{\mathsf{T}} \in \mathbb{R}_{>0}^2$. During training, we update $\bm{Q}_i$ smoothly via unconstrained 3-DoF rotation parameters. As shown in Fig.~\ref{fig:surfel_param}(b), we separate the radiometric properties of $S_i$ into two scalars with distinct physical roles: ray opacity $\alpha_i \in (0, 1)$, which controls how strongly the surfel blocks radar rays from reaching downstream surfaces, and backscattering coefficient $\rho_i \ge 0$, which scales local return intensity without affecting ray transmission.

Let $\bm{B}_i^{\mathrm{w}} = [s_{i1}\bm{t}_{i1},\, s_{i2}\bm{t}_{i2}] \allowbreak\in \mathbb{R}^{3\times 2}$ be the scaled tangent basis in world coordinates and $\bm{B}_i = \bm{R}(\theta, \varphi)\bm{B}_i^{\mathrm{w}}$ be its counterpart in $O_{\mathrm{r}}\text{-}xyz$. Any point on the planar disk of $S_i$ is written in local 2D tangent coordinates $\bm{\xi} = [u, v]^{\mathsf{T}} \in \mathbb{R}^2$ as:
\begin{equation}
\begin{aligned}
    \bm{p}_i(\bm{\xi}) &= \bm{c}_i + \bm{B}_i \bm{\xi}, \\
    G(\bm{\xi}) &= \exp\!\bigl(-\tfrac{1}{2}(u^2 + v^2)\bigr), \qquad \|\bm{\xi}\|_2 < \kappa,
\end{aligned}
    \label{eq:surfel_plane}
\end{equation}
where $G(\bm{\xi})$ is the 2D Gaussian kernel and $\kappa > 0$ truncates the elliptical support. Because $S_i$ has zero thickness along $\bm{n}_i$, radar rays from different views always intersect the exact same tangent plane.

\subsection{Resolution-Decoupled Differentiable SAR Forward Rendering}
\label{sec:method_forward}

\begin{figure}[width=\columnwidth,pos=!t]
    \centering
    \includegraphics[width=0.98\columnwidth]{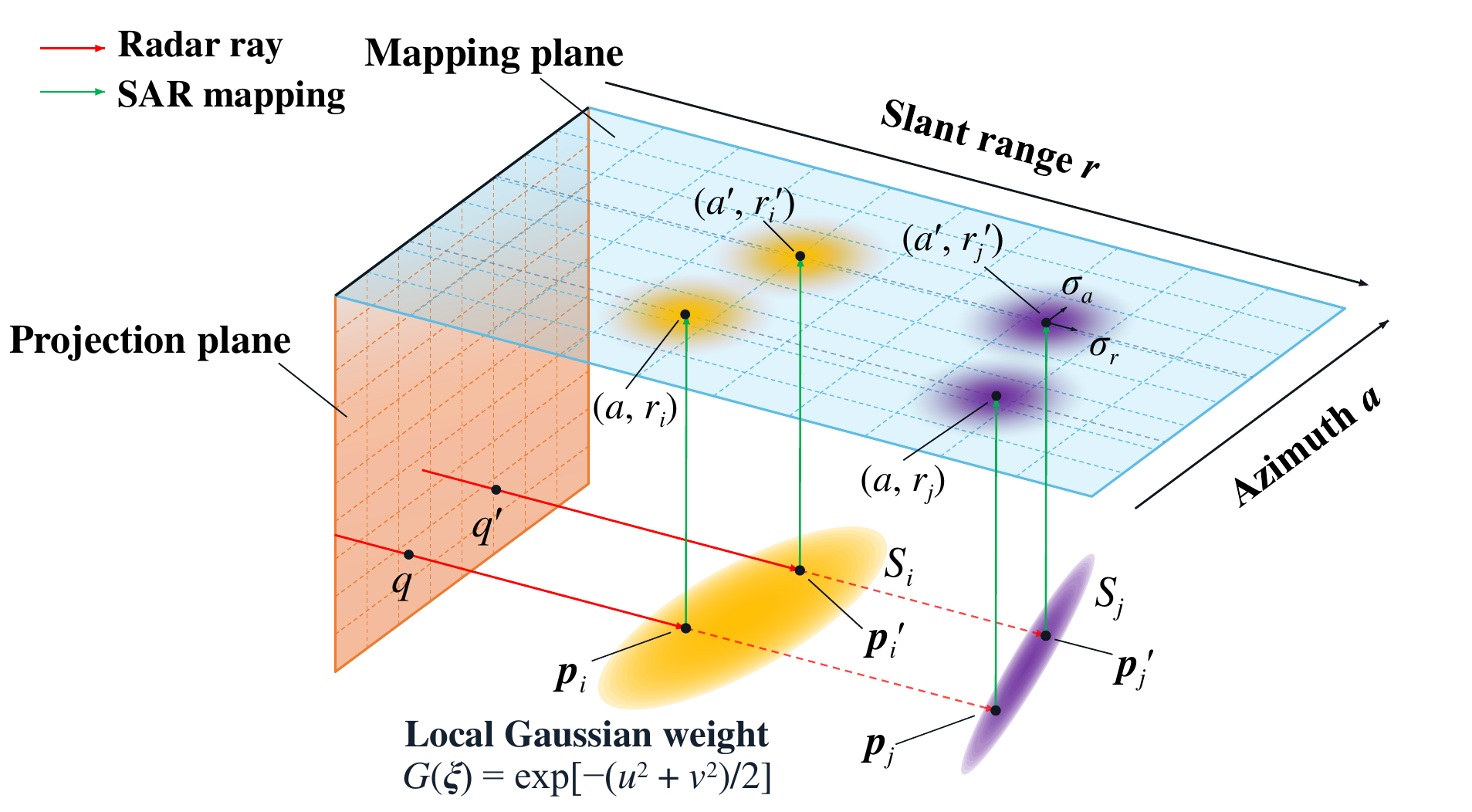}
    \caption{Dual-plane differentiable SAR forward rendering on oriented 2D Gaussian surfels. Parallel orthographic rays $q, q'$ from the projection plane intersect planar surfels $S_i, S_j$ at exact 3D points $\bm{p}_i, \bm{p}_j$ to evaluate local Gaussian weights $G(\bm{\xi})$ and occlusion-aware visibility, before mapping visible returns onto azimuth--slant-range coordinates $(a, r_i)$ on the mapping plane.}
    \label{fig:forward_mapping}
\end{figure}

Our differentiable renderer models SAR image formation in two coupled stages (Fig.~\ref{fig:forward_mapping}): (i)~parallel radar-ray--surfel intersection and occlusion evaluation on the projection plane $O_{\mathrm{r}}\text{-}xy$, and (ii)~resolution-decoupled energy mapping and accumulation on the imaging plane $(a, r)$.

\subsubsection{Exact Ray--Surfel Intersection and Occlusion-Aware Visibility}
\label{sec:method_intersect}

Let $\bm{q}_{xy} = [x_q, y_q]^{\mathsf{T}}$ be a discrete ray origin on the projection plane $O_{\mathrm{r}}\text{-}xy$ with grid spacings $(\Delta x, \Delta y)$. Splitting $\bm{B}_i \in \mathbb{R}^{3\times 2}$ into its upper $2\times 2$ block $\bm{B}_{i,xy}$ and third row $\bm{b}_{i,z}^{\mathsf{T}} \in \mathbb{R}^{1\times 2}$, we obtain the intersection between ray $q$ (along $+z$) and the plane of $S_i$ in closed form:
\begin{equation}
    \bm{\xi}_{iq} = \bm{B}_{i,xy}^{-1}\!\left(\bm{q}_{xy} - \bm{c}_{i,xy}\right), \qquad z_{iq} = c_{iz} + \bm{b}_{i,z}^{\mathsf{T}}\bm{\xi}_{iq},
    \label{eq:ray_intersect}
\end{equation}
giving local coordinates $\bm{\xi}_{iq} = [u_{iq}, v_{iq}]^{\mathsf{T}}$ and LOS hit depth $z_{iq}$. We retain valid front-facing intersections satisfying $|\det \bm{B}_{i,xy}| > \epsilon_{\det}$, $\|\bm{\xi}_{iq}\|_2 < \kappa$, $\bm{n}_i^{\mathsf{T}}\bm{e}_z < 0$, and world height $Y_{iq} \ge 0$. Applying a low-pass screen-space filter with smooth falloff at $\|\bm{\xi}_{iq}\|_2 = \kappa$ gives the filtered weight $g_{iq} \in [0, 1]$ and bounded hit opacity:
\begin{equation}
    o_{iq} = \min\bigl(\alpha_i g_{iq},\; o_{\max}\bigr),
    \label{eq:hit_opacity}
\end{equation}
where $o_{\max} < 1$ avoids zero transmittance and vanishing gradients.

For all valid hits $\mathcal{I}_q$ along ray $q$, the remaining transmittance $T_q$ and total ray coverage $C_q$ are:
\begin{equation}
    T_q = \prod_{j \in \mathcal{I}_q} (1 - o_{jq}), \qquad C_q = 1 - T_q.
    \label{eq:transmittance}
\end{equation}
To concentrate ray visibility onto the frontmost illuminated surface in a smooth, differentiable manner without hard depth sorting, we define the visibility weight $w_{iq}$ of surfel $S_i$ along ray $q$ as:
\begin{equation}
    w_{iq} = C_q \pi_{iq}, \qquad \pi_{iq} = \frac{o_{iq}\exp(-z_{iq}/\tau_z)}{\sum_{j \in \mathcal{I}_q} o_{jq}\exp(-z_{jq}/\tau_z)},
    \label{eq:visibility}
\end{equation}
where temperature $\tau_z > 0$ controls depth sharpness while preserving total ray coverage ($\sum_{i \in \mathcal{I}_q} w_{iq} = C_q$). Together, Eqs.~\eqref{eq:ray_intersect}--\eqref{eq:visibility} model foreshortening, layover, self-occlusion, and cast shadows within a single-bounce non-coherent framework.

\subsubsection{Azimuth--Slant-Range Mapping and Analytic Pixel-Integrated PSF}
\label{sec:method_psf}

Each visible 3D hit point $\bm{p}_{iq} = [x_q, y_q, z_{iq}]^{\mathsf{T}}$ maps to azimuth and slant-range coordinates $(a_q, r_{iq})$ on the imaging plane:
\begin{equation}
    a_q = x_q, \qquad r_{iq} = \sqrt{y_q^2 + z_{iq}^2}.
    \label{eq:az_range_map}
\end{equation}
Whenever scatterers at different heights share the same slant distance $r_{iq}$, Eq.~\eqref{eq:az_range_map} sums their returns into the same range cell, reproducing near-range layover.

\begin{figure}[width=\columnwidth,pos=!t]
    \centering
    \includegraphics[width=0.96\columnwidth]{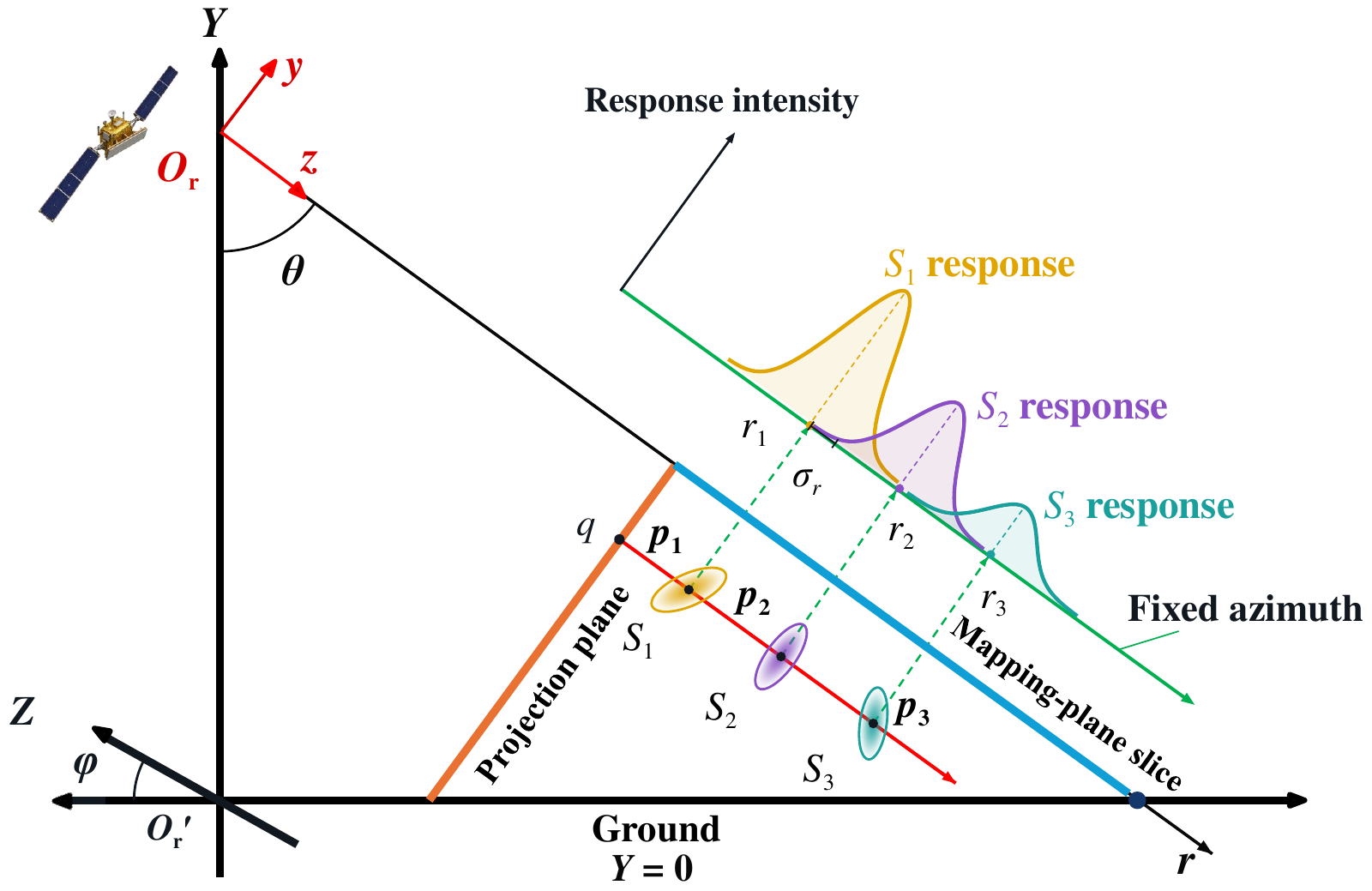}
    \caption{Cross-sectional view of multi-surfel occlusion and resolution-decoupled slant-range PSF accumulation at a fixed azimuth slice. Intersections $\bm{p}_1, \bm{p}_2, \bm{p}_3$ on surfels $S_1, S_2, S_3$ along ray $q$ map to slant ranges $r_1, r_2, r_3$, depositing visibility-weighted Gaussian responses governed by $\sigma_r$.}
    \label{fig:psf_res}
\end{figure}

In physical SAR systems, spatial resolutions ($\mathrm{FWHM}_a$, $\mathrm{FWHM}_r$) are governed by synthetic aperture length and signal bandwidth rather than primitive size. Instead of projecting surfel footprints directly onto pixels, we model the radar impulse response as a unit-integral 2D Gaussian PSF (Fig.~\ref{fig:psf_res}):
\begin{equation}
    h(a, r) = \frac{1}{2\pi\sigma_a\sigma_r}\exp\!\left(-\frac{a^2}{2\sigma_a^2} - \frac{r^2}{2\sigma_r^2}\right),
    \label{eq:psf_cont}
\end{equation}
and integrate $h(a, r)$ analytically over each pixel bin $\Omega_{mn} = [a_n - \tfrac{1}{2}\Delta a,\, a_n + \tfrac{1}{2}\Delta a] \times [r_m - \tfrac{1}{2}\Delta r,\, r_m + \tfrac{1}{2}\Delta r]$ ($m = 1, \dots, N_r$; $n = 1, \dots, N_a$):
\begin{equation}
\begin{aligned}
    K_{mn}(a_q, r_{iq}) &= \iint_{\Omega_{mn}} h(a' - a_q,\, r' - r_{iq})\,\mathrm{d}a'\,\mathrm{d}r' \\
    &= K_n^{a}(a_q; \sigma_a)\, K_m^{r}(r_{iq}; \sigma_r).
\end{aligned}
    \label{eq:psf_bin}
\end{equation}

The 1D bin-integrated weight along slant range has a closed-form error-function expression:
\begin{equation}
\begin{aligned}
    K_m^{r}(r; \sigma_r) = \frac{1}{2}\Biggl[&\operatorname{erf}\!\Bigl(\frac{r_m + \Delta r/2 - r}{\sqrt{2}\sigma_r}\Bigr) \\
    &-\, \operatorname{erf}\!\Bigl(\frac{r_m - \Delta r/2 - r}{\sqrt{2}\sigma_r}\Bigr)\Biggr],
\end{aligned}
    \label{eq:erf_bin}
\end{equation}
and $K_n^{a}(a; \sigma_a)$ takes the same form along azimuth. We calibrate $(\sigma_a, \sigma_r)$ once by 1D root finding so that the discrete response matches any prescribed ($\mathrm{FWHM}_a$, $\mathrm{FWHM}_r$) on pixel grid $(\Delta a, \Delta r)$. Summing visible returns over all rays $q$ gives the rendered $N_r \times N_a$ SAR intensity image $\widehat{I}$:
\begin{equation}
    \widehat{I}_{mn} = \eta \sum_q \sum_{i \in \mathcal{I}_q} \rho_i\, w_{iq}\, K_{mn}(a_q, r_{iq}), \qquad \eta = \frac{\Delta x\,\Delta y}{\Delta a},
    \label{eq:forward_final}
\end{equation}
where the scaling factor $\eta$ preserves total scattering energy regardless of ray sampling density. Equation~\eqref{eq:forward_final} thus separates 3D surfel geometry $(\bm{c}_i, \bm{B}_i)$, sensor spatial resolution ($\mathrm{FWHM}_a$, $\mathrm{FWHM}_r$), and pixel spacing $(\Delta a, \Delta r)$.

\subsection{Physically Guided Inverse Optimization}
\label{sec:method_inv}

\subsubsection{Gradient Propagation and Intensity-Supervised Reconstruction}
\label{sec:method_inv_sim}

Differentiating Eq.~\eqref{eq:forward_final} with respect to surfel center $\bm{c}_j$ reveals two complementary gradient paths:
\begin{equation}
\begin{aligned}
    \frac{\partial \widehat{I}_{mn}}{\partial \bm{c}_j} &= \eta \sum_q \sum_{i \in \mathcal{I}_q} \rho_i \Biggl[ K_{mn}(a_q, r_{iq})\frac{\partial w_{iq}}{\partial \bm{c}_j} \\
    &\qquad +\, w_{iq}\frac{\partial K_{mn}(a_q, r_{iq})}{\partial r_{iq}}\,\frac{z_{iq}}{r_{iq}}\,\frac{\partial z_{iq}}{\partial \bm{c}_j}\Biggr].
\end{aligned}
    \label{eq:grad_paths}
\end{equation}
The first term ($\partial w_{iq}/\partial \bm{c}_j$) moves surfels across the projection plane $O_{\mathrm{r}}\text{-}xy$ to match target contours and shadow edges, while the second term ($\partial K_{mn}/\partial r_{iq}$) shifts surfels along the radar LOS to resolve slant-range height across multiple views.

Unlike optical color values bounded in $[0, 1]$, SAR backscattering $\rho_i \ge 0$ has no upper bound. As a result, the product $\rho_i w_{iq}$ in Eq.~\eqref{eq:forward_final} has a scale ambiguity $(\alpha_i, \rho_i) \mapsto (\alpha_i/c,\, c\rho_i)$ for $c > 1$. Under standard $\alpha^2$-weighted depth-distortion losses, the optimizer can shrink $\alpha_i \to 0$ while raising $\rho_i \gg 1$, turning solid surfaces into semi-transparent clouds without increasing the image error. To avoid this ambiguity in a single training stage, we minimize the combined loss:
\begin{equation}
    \mathcal{L} = \mathcal{L}_{\mathrm{img}} + \mathcal{L}_{\mathrm{geom}} + \mathcal{L}_{\mathrm{phys}}.
    \label{eq:loss_total}
\end{equation}

\textbf{Image Fitting Loss.} To handle the wide dynamic range of SAR intensity, $\mathcal{L}_{\mathrm{img}}$ combines linear $\ell_1$, DSSIM, and log-intensity $\ell_1$ terms:
\begin{equation}
\begin{aligned}
    \mathcal{L}_{\mathrm{img}} &= (1 - \lambda_s)\|\widehat{I} - I\|_1 + \lambda_s\,\mathcal{L}_{\mathrm{DSSIM}}(\widehat{I}, I) \\
    &\quad +\, \lambda_{\log}\,\|\log(\widehat{I} + \varepsilon) - \log(I + \varepsilon)\|_1,
\end{aligned}
    \label{eq:loss_img}
\end{equation}
where $\varepsilon > 0$ avoids numerical instability in dark shadow regions.

\textbf{Coverage-Detached Geometric Regularization.} The geometric loss $\mathcal{L}_{\mathrm{geom}} = \lambda_d\mathcal{L}_{\mathrm{dist}} + \lambda_n\mathcal{L}_{\mathrm{norm}}$ encourages surfels along each ray to concentrate in depth and align with the local surface normal:
\begin{equation}
    \mathcal{L}_{\mathrm{dist}} = \frac{1}{|\mathcal{V}_c|}\sum_{q \in \mathcal{V}_c}\operatorname{sg}(C_q)^2 \sum_{i,j \in \mathcal{I}_q} \pi_{iq}\pi_{jq}|z_{iq} - z_{jq}|,
    \label{eq:loss_dist}
\end{equation}
\begin{equation}
    \mathcal{L}_{\mathrm{norm}} = \frac{1}{W_{\mathcal{V}}}\sum_{q \in \mathcal{V}}\sum_{i \in \mathcal{I}_q} w_{iq}\bigl(1 - \bm{n}_i^{\mathsf{T}}\bm{N}_q\bigr),
    \label{eq:loss_norm}
\end{equation}
where $\operatorname{sg}(\cdot)$ stops gradients through ray coverage $C_q$ over active rays $\mathcal{V}_c$ so depth spread cannot be reduced simply by lowering $\alpha_i$, $W_{\mathcal{V}} = \sum_{q \in \mathcal{V}}\sum_{i \in \mathcal{I}_q} w_{iq}$ normalizes total visibility, and $\bm{N}_q \in \mathbb{S}^2$ is the finite-difference normal computed from the rendered projection depth map over valid rays $\mathcal{V}$.

\textbf{Opacity and Scattering Priors.} To anchor the scattering scale and encourage opaque target surfaces ($\alpha_i \to 1$, $\rho_i \approx 1$), $\mathcal{L}_{\mathrm{phys}}$ combines log-reflectivity regularization with a binary opacity term:
\begin{equation}
    \mathcal{L}_{\mathrm{phys}} = \frac{\lambda_\rho}{N}\sum_{i=1}^{N}(\log \rho_i)^2 + \frac{\lambda_b\,\chi_{\mathrm{cool}}(t)}{N}\sum_{i=1}^{N}\alpha_i(1 - \alpha_i),
    \label{eq:loss_phys}
\end{equation}
where $\chi_{\mathrm{cool}}(t) \in \{0, 1\}$ pauses the binary opacity penalty right after opacity resets, paired with a half-space penalty keeping surfels above $Y \ge 0$.

\textbf{Adaptive Surfel Control.} During optimization, we refine the surfel set periodically using three operations: (i)~\emph{coplanar major-axis splitting} divides large surfels with strong position gradients into two smaller surfels shifted along $\pm\bm{t}_{i1}$ within the same tangent plane, adding detail without disturbing surface normals; (ii)~\emph{cooldown opacity resets} periodically lower opacities while setting $\chi_{\mathrm{cool}}(t) = 0$, clearing floating surfels while letting true surface surfels recover; and (iii)~\emph{multi-view visibility pruning} removes surfels with very low opacity, negligible scattering contribution, or visibility in fewer than $V_{\mathrm{prune}}$ views, cleaning up hidden interior surfels while keeping overhanging parts such as gun barrels.

\subsubsection{Target--Shadow Region Supervision for Measured SAR}
\label{sec:method_mstar}

In measured spotlight SAR images, strong coherent speckle, aspect-sensitive corner reflections, and large incidence angles ($\theta \approx 73^\circ$) make direct pixel-intensity fitting difficult from sparse views. For such field data, we operate on the same surfel representation and forward renderer by fixing unit reflectivity ($\rho_i \equiv 1$) and synthesizing differentiable target-illumination and ground-shadow probability maps $(\widehat{M}^{\mathrm{tar}}, \widehat{M}^{\mathrm{shd}}) \in [0, 1]^{N_r\times N_a}$ \citep{fu2023extension}.

Specifically, setting $\rho_i \equiv 1$ in Eq.~\eqref{eq:forward_final} gives the unit-reflectivity target return $U_{mn}$. Meanwhile, we trace rays to the ground plane $Y = 0$ to compute ground-ray transmittance $T_q^{\mathrm{gnd}} = \prod_{j \in \mathcal{I}_q^{\mathrm{gnd}}}(1 - o_{jq})$ after attenuation by target surfels. Filtering the visible and unoccluded ground returns with the PSF kernel in Eq.~\eqref{eq:psf_bin} yields visible ground energy $E^{\mathrm{vis}}_{mn}$ and reference clear-ground energy $E^{\mathrm{clr}}_{mn}$, from which we compute the two region maps as:
\begin{equation}
\begin{aligned}
    \widehat{M}^{\mathrm{tar}}_{mn} &= 1 - \exp\!\biggl(-\frac{U_{mn}}{\beta}\biggr), \\
    \widehat{M}^{\mathrm{shd}}_{mn} &= \operatorname{clip}\!\biggl(1 - \frac{E^{\mathrm{vis}}_{mn}}{E^{\mathrm{clr}}_{mn}},\; 0,\; 1\biggr),
\end{aligned}
    \label{eq:mstar_regions}
\end{equation}
where $\beta > 0$ is a fixed scale proportional to $E^{\mathrm{clr}}_{mn}$. We supervise $(\widehat{M}^{\mathrm{tar}}, \widehat{M}^{\mathrm{shd}})$ with segmented target and shadow masks $(M^{\mathrm{tar}}, M^{\mathrm{shd}})$ using region-and-contour matching losses, combined with $\mathcal{L}_{\mathrm{geom}}$, local tangent-plane smoothness, bounded surfel aspect ratio, and $Y \ge 0$ support to jointly fit near-range target returns and far-range cast shadows.

\subsection{Surface Mesh Extraction}
\label{sec:method_tsdf}

To extract explicit closed 3D triangle meshes from the optimized planar surfels (Fig.~\ref{fig:workflow}), we fuse multi-view orthographic depth maps using only the converged geometric parameters $\{(\bm{c}_i, \bm{B}_i, \alpha_i)\}$ independent of $\rho_i$. Specifically, we render orthographic depth maps across multi-elevation auxiliary views $\{v\}$ via Eqs.~\eqref{eq:ray_intersect}--\eqref{eq:visibility}. Along each ray $q$, rather than using mean depth which can be shifted by residual outliers, we take the visibility-weighted median depth $D_v(q)$ (the hit depth where cumulative visibility reaches $0.5\,C_v(q)$) and filter out low-confidence rays with insufficient coverage or high depth spread.

We then project each voxel center $\bm{x} \in \mathbb{R}^3$ in the target volume into view $v$ via Eq.~\eqref{eq:radar_coord} to obtain its ray coordinates $\pi_v(\bm{x})$ and LOS depth $z_v(\bm{x})$. With signed depth difference $d_v(\bm{x}) = D_v(\pi_v(\bm{x})) - z_v(\bm{x})$ and truncation band $\mu > 0$, we integrate the TSDF field as:
\begin{equation}
    \Phi(\bm{x}) = \frac{\sum_{v} w_v(\bm{x})\,\operatorname{clip}\bigl(d_v(\bm{x})/\mu,\; -1,\; 1\bigr)}{\sum_{v} w_v(\bm{x})},
    \label{eq:tsdf_fuse}
\end{equation}
weighted by ray confidence $w_v(\bm{x})$ over voxels visible in at least $V_{\min}$ views. Finally, we apply Marching Cubes to extract the zero-level surface $\Phi(\bm{x}) = 0$, clip at $Y \ge 0$, and retain the largest connected component (with optional Taubin mesh smoothing \citep{taubin1995signal} under sparse measured views) to obtain the final 3D triangle mesh.

%% file: tables/tab0_notations.tex
\begin{table}[width=\columnwidth,pos=!b]
\centering
\caption{Summary of primary mathematical notations in SAR-2DGS.}
\label{tab:notations}
\footnotesize
\setlength{\tabcolsep}{3.5pt}
\setlength{\extrarowheight}{1.5pt}
\renewcommand{\arraystretch}{1.20}
\setlength{\doublerulesep}{2.0pt}
\begin{tabular*}{\tblwidth}{@{\extracolsep{\fill}}ll>{\raggedright\arraybackslash}p{4.80cm}@{}}
\hline\hline
\textbf{Notation} & \textbf{Domain} & \textbf{Description} \\
\hline
$\bm{c}_i$ & $\mathbb{R}^3$ & 3D center position of the $i$-th surfel $S_i$ \\
\hline
$\bm{Q}_i$ & $\mathrm{SO}(3)$ & Local orientation matrix $[\bm{t}_{i1},\, \bm{t}_{i2},\, \bm{n}_i]$ of $S_i$ \\
\hline
$\bm{s}_i$ & $\mathbb{R}_{>0}^2$ & Principal tangent scale vector $[s_{i1},\, s_{i2}]^{\mathsf{T}}$ of $S_i$ \\
\hline
$\bm{B}_i$ & $\mathbb{R}^{3\times 2}$ & Scaled tangent basis $[s_{i1}\bm{t}_{i1},\, s_{i2}\bm{t}_{i2}]$ in $O_{\mathrm{r}}\text{-}xyz$ \\
\hline
$\alpha_i$ & $(0, 1)$ & Ray-attenuation opacity of surfel $S_i$ \\
\hline
$\rho_i$ & $\mathbb{R}_{\ge 0}$ & Non-coherent backscattering coefficient of $S_i$ \\
\hline
$\bm{\xi}_{iq}$ & $\mathbb{R}^2$ & Local tangent coordinates $[u_{iq},\, v_{iq}]^{\mathsf{T}}$ on $S_i$ \\
\hline
$z_{iq},\, r_{iq}$ & $\mathbb{R}_{>0}$ & Ray--surfel hit depth and mapped slant range \\
\hline
$g_{iq},\, o_{iq},\, w_{iq}$ & $[0, 1]$ & Local Gaussian weight, hit opacity, and visibility \\
\hline
$C_q,\, T_q$ & $[0, 1]$ & Cumulative ray coverage and residual transmittance \\
\hline
$\sigma_a,\, \sigma_r$ & $\mathbb{R}_{>0}$ & Calibrated azimuth and slant-range PSF scales \\
\hline
$I,\, \widehat{I}$ & $\mathbb{R}_{\ge 0}^{N_r\times N_a}$ & Observed and rendered 2D SAR intensity images \\
\hline
$\widehat{M}^{\mathrm{tar}},\, \widehat{M}^{\mathrm{shd}}$ & $[0, 1]^{N_r\times N_a}$ & Rendered target and ground-shadow probability maps \\
\hline\hline
\end{tabular*}
\end{table}

%% file: sections/04_experiments.tex

\section{Experiments and Results}
\label{sec:experiments}

In this section, we evaluate the proposed SAR-2DGS framework through forward SAR rendering tests and multi-view 3D reconstruction experiments. We first define the 3D surface evaluation metrics and describe our implementation details and baseline settings. Next, we test the forward renderer on canonical cuboids and representative 3D CAD models to verify its layover, shadow, and spatial resolution behavior. Finally, we evaluate 3D surface reconstruction accuracy, runtime efficiency, and ablation performance on five simulated vehicle targets, followed by real-data experiments on measured MSTAR T-72 images.

\subsection{Evaluation Metrics}
\label{sec:exp_metrics}

For simulated targets with reference 3D CAD models, we compare the reconstructed triangle mesh $\mathcal{M}_{\mathrm{pred}}$ with the ground-truth mesh $\mathcal{M}_{\mathrm{gt}}$ directly in the world coordinate system without rigid alignment. Specifically, we sample point sets $\mathcal{P} \subset \mathcal{M}_{\mathrm{pred}}$ and $\mathcal{G} \subset \mathcal{M}_{\mathrm{gt}}$ of size $N_s = 65{,}536$ uniformly by facet area from the reconstructed mesh and the visible outer surface of the ground-truth model ($Y \ge 0$), respectively, and evaluate five 3D surface metrics:
\begin{itemize}
    \item \emph{Accuracy ($\mathrm{Acc}$), Completeness ($\mathrm{Comp}$), and Chamfer Distance ($\mathrm{CD}$)}: $\mathrm{Acc}$ measures the mean distance from reconstructed points to the reference surface, $\mathrm{Comp}$ measures the reverse distance from the reference surface to the reconstruction, and $\mathrm{CD}$ is their symmetric average:
    \begin{equation}
    \begin{aligned}
        \mathrm{Acc} &= \frac{1}{|\mathcal{P}|}\sum_{\bm{p}\in\mathcal{P}}\min_{\bm{g}\in\mathcal{G}}\|\bm{p}-\bm{g}\|_2, \\
        \mathrm{Comp} &= \frac{1}{|\mathcal{G}|}\sum_{\bm{g}\in\mathcal{G}}\min_{\bm{p}\in\mathcal{P}}\|\bm{g}-\bm{p}\|_2, \\
        \mathrm{CD} &= \frac{1}{2}\bigl(\mathrm{Acc} + \mathrm{Comp}\bigr).
    \end{aligned}
        \label{eq:metric_cd}
    \end{equation}
    \item \emph{Surface F1-score ($\mathrm{F1}$)}: The harmonic mean of surface precision $P(\tau)$ and recall $R(\tau)$ at a distance threshold $\tau$ set to $2\%$ of the ground-truth bounding-box diagonal:
    \begin{equation}
        \mathrm{F1} = \frac{2\,P(\tau)\,R(\tau)}{P(\tau) + R(\tau)},
        \label{eq:metric_f1}
    \end{equation}
    where $P(\tau)$ and $R(\tau)$ denote the fractions of points in $\mathcal{P}$ and $\mathcal{G}$ within distance $\tau$ of the opposite surface.
    \item \emph{Normal Consistency ($\mathrm{NC}$)}: Evaluates local facet orientation agreement between $\mathcal{P}$ and $\mathcal{G}$:
    \begin{equation}
        \mathrm{NC} = \frac{1}{2|\mathcal{P}|}\sum_{\bm{p}\in\mathcal{P}}\bigl|\bm{n}(\bm{p})^{\mathsf{T}}\bm{n}(\bm{g}^*)\bigr| + \frac{1}{2|\mathcal{G}|}\sum_{\bm{g}\in\mathcal{G}}\bigl|\bm{n}(\bm{g})^{\mathsf{T}}\bm{n}(\bm{p}^*)\bigr|,
        \label{eq:metric_nc}
    \end{equation}
    where $\bm{n}(\cdot)$ denotes the unit facet normal, and $\bm{g}^* \in \mathcal{G}$, $\bm{p}^* \in \mathcal{P}$ are the nearest neighbors of $\bm{p}$ and $\bm{g}$.
\end{itemize}

In addition, 2D rendering consistency on held-out simulated views is measured using the peak signal-to-noise ratio (PSNR, in dB), whereas 2D projection consistency on measured MSTAR data (where 3D ground truth is unavailable) is evaluated via the intersection over union ($\mathrm{IoU}$) on target and shadow masks.

\subsection{Implementation Details}
\label{sec:exp_setup}

We implement all experiments in PyTorch and run them sequentially on a single NVIDIA GeForce RTX~5060 Laptop GPU (8~GB VRAM) using the Adam optimizer \citep{kingma2015adam}. For simulated 3D target reconstruction, we do not use any target-specific CAD prior; instead, we initialize the scene as an upper hemisphere of $N_0 = 8{,}000$ surfels with a radius of $5.5$~m above the ground plane $Y = 0$ and train for $25{,}000$ iterations. Across all simulated targets, we fix the loss weights in Eqs.~\eqref{eq:loss_total}--\eqref{eq:loss_phys} to $\lambda_s = 0.20$, $\lambda_{\log} = 0.030$ ($\varepsilon = 0.01$), $\lambda_d = 0.004$, $\lambda_n = 0.006$, $\lambda_\rho = 0.001$, and $\lambda_b = 0.0015$. We apply adaptive coplanar splitting, periodic opacity resets (at $4{,}000$, $8{,}000$, and $12{,}000$ iterations with a $1{,}200$-iteration cooldown window), and multi-view visibility pruning during the first $16{,}000$ iterations. After that, we keep the number of surfels fixed for fine geometric optimization before extracting the final mesh via orthographic TSDF fusion ($V_{\min} = 3$).

We compare our method with two pioneering differentiable SAR rendering baselines under the identical world coordinate system and $Y \ge 0$ ground clipping: (1)~DSR / Extended-DSR \citep{fu2022dsr,fu2023extension}, the representative mesh-based differentiable SAR renderer, which starts from an initial spherical mesh and trains for $500$ epochs with illumination supervision, Laplacian and edge-angle smoothing, and coarse-to-fine midpoint subdivision ($642$~vertices / $1{,}280$~facets to $2{,}562$~vertices / $5{,}120$~facets); and (2)~SAR-GS \citep{sargs2025}, the pioneering Gaussian-splatting-based SAR reconstruction method, which starts from the same upper hemisphere and trains for $30{,}000$ iterations with 3D Gaussian densification and pruning, followed by Screened Poisson surface reconstruction \citep{kazhdan2013screened} to convert the reconstructed point clouds into explicit triangle meshes for surface-level evaluation.

\begin{figure*}[width=\textwidth,pos=!t]
    \centering
    \includegraphics[width=0.98\textwidth]{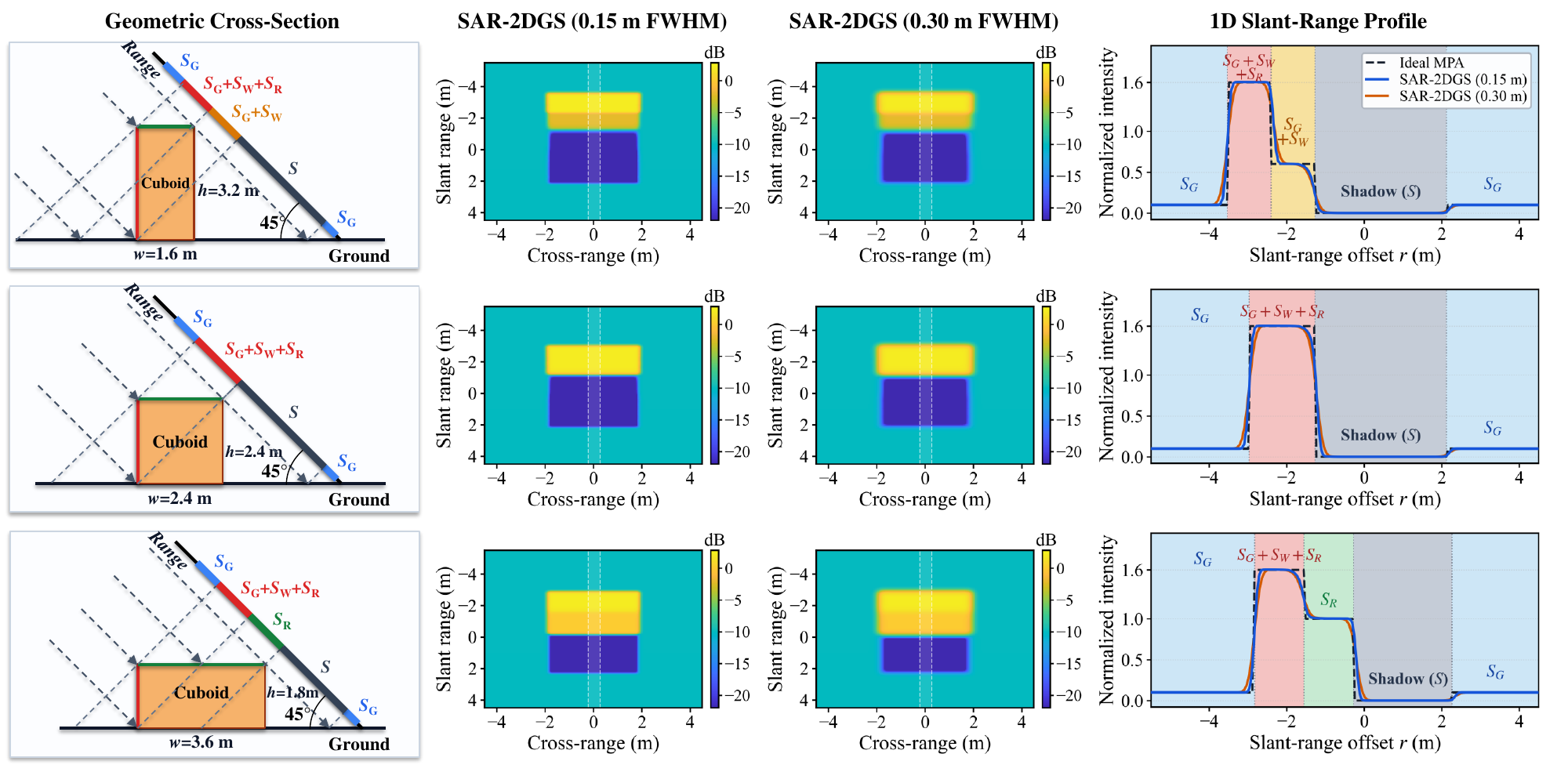}
    \caption{Forward rendering validation on canonical rectangular cuboids resting on a horizontal ground plane at $\theta = 45^\circ, \varphi = 0^\circ$. From top to bottom, the three rows correspond to $w/h = 0.5 < \cot 45^\circ$ ($w = 1.6$~m, $h = 3.2$~m), $w/h = 1.0 = \cot 45^\circ$ ($w = 2.4$~m, $h = 2.4$~m), and $w/h = 2.0 > \cot 45^\circ$ ($w = 3.6$~m, $h = 1.8$~m). From left to right, the columns display the side-looking scattering cross-section, 2D SAR intensity images (in dB) rendered by SAR-2DGS at $0.15$~m and $0.30$~m FWHM, and 1D slant-range intensity profiles compared against the analytical MPA step solution.}
    \label{fig:cuboid}
\end{figure*}

\subsection{Forward SAR Rendering Validation}
\label{sec:exp_forward}

Before evaluating 3D reconstruction, we first conduct forward rendering experiments to verify that our renderer accurately reproduces side-looking SAR layover, ground shadows, and prescribed spatial resolutions.

\subsubsection{Canonical Cuboid Layover, Shadow, and Resolution Verification}
\label{sec:exp_cuboid}

To verify how our renderer models side-looking layover, occlusion shadowing, and spatial resolution across distinct geometric regimes, we first simulate a flat-topped rectangular cuboid of roof width $w$ and wall height $h$ placed on a horizontal ground plane ($Y = 0$). Under side-looking illumination at incidence angle $\theta$, the SAR image of the cuboid contains four scattering regions: background ground scattering ($S_G$), front-wall scattering ($S_W$), roof scattering ($S_R$), and the occluded ground shadow ($S$). To separate each component clearly, we assign uniform backscattering values of $0.1$, $0.5$, and $1.0$ to the ground, vertical walls, and roof, respectively. Along slant range, the ordering of layover and single-surface regions is determined by the ratio $w/h$ relative to $\cot\theta$.

We set $\theta = 45^\circ$ ($\cot 45^\circ = 1.0$) and $\varphi = 0^\circ$ on a $256 \times 256$ grid ($\Delta a = \Delta r = 0.055$~m), and test three cuboid sizes covering all geometric cases, as shown in Fig.~\ref{fig:cuboid}:
\begin{enumerate}
    \item \emph{Tall cuboid ($w/h < \cot\theta$, first row of Fig.~\ref{fig:cuboid})}: With $w = 1.6$~m and $h = 3.2$~m ($w/h = 0.5$), the roof return ends at a nearer slant range than the bottom of the front wall. From near range to far range, the intensity rises from ground return $S_G$ ($0.1$) to the triple-overlap layover region $S_G + S_W + S_R$ ($1.6$), drops to an intermediate wall-and-ground plateau $S_G + S_W$ ($0.6$), and falls to zero in the shadow zone ($S$) before returning to $S_G$.
    \item \emph{Critical cuboid ($w/h = \cot\theta$, second row of Fig.~\ref{fig:cuboid})}: When $w = 2.4$~m and $h = 2.4$~m ($w/h = 1.0$), the far edge of the roof and the bottom edge of the front wall fall into the same slant-range bin. The intermediate step disappears, leaving a single layover plateau $S_G + S_W + S_R$ ($1.6$) followed directly by the shadow zone ($S$).
    \item \emph{Wide cuboid ($w/h > \cot\theta$, third row of Fig.~\ref{fig:cuboid})}: Increasing the roof width to $w = 3.6$~m with $h = 1.8$~m ($w/h = 2.0$) extends the roof return past the front-wall layover zone, creating a roof-only plateau $S_R$ ($1.0$) between $S_G + S_W + S_R$ and the shadow ($S$).
\end{enumerate}

The fourth column of Fig.~\ref{fig:cuboid} compares our rendered 1D slant-range profiles (averaged over the central strip marked by white dashed lines) with the analytical MPA step curve. In the unoccluded ground region ($S_G$), the rendered intensity stays flat at $0.100$, matching the ground value of $0.100$. In the triple-overlap layover zone ($S_G + S_W + S_R$), the rendered plateau reaches $1.601\text{--}1.606$ across the three cuboids, which agrees closely with the theoretical sum $0.1 + 0.5 + 1.0 = 1.600$. On the intermediate steps, the wall-and-ground plateau ($S_G + S_W$) in the tall cuboid settles at $0.599$ ($0.15$~m FWHM) and $0.598$ ($0.30$~m FWHM) compared with the theoretical $0.600$, while the roof-only plateau ($S_R$) in the wide cuboid reaches $1.003$ compared with $1.000$. Across the shadow region ($S$) of all three models, the rendered intensity drops to $0.000$, confirming that occluded ground surfels are fully blocked without background leakage.

Comparing the second and third columns together with the blue ($0.15$~m FWHM) and orange ($0.30$~m FWHM) curves in the fourth column shows how our renderer controls spatial resolution by adjusting $(\sigma_a, \sigma_r)$ in Eq.~\eqref{eq:psf_bin} on the exact same surfel model. At $0.15$~m FWHM, the 2D SAR images show sharp range and azimuth edges, and the 1D profiles rise and fall steeply across boundaries, keeping wide flat plateaus even on narrow ($1.0\text{--}1.2$~m) steps such as $S_G + S_W$ and $S_R$. Changing the resolution to $0.30$~m FWHM widens the 2D PSF kernel, producing softer edges in the 2D dB images and gentler slopes in the 1D profiles. Even so, both curves cross the theoretical step boundaries at their exact midpoints and reach the same interior plateau levels, confirming that resolution broadening is decoupled from surfel size while preserving total scattering energy.

\begin{figure*}[width=\textwidth,pos=!p]
    \centering
    \includegraphics[width=0.92\textwidth,height=0.89\textheight,keepaspectratio]{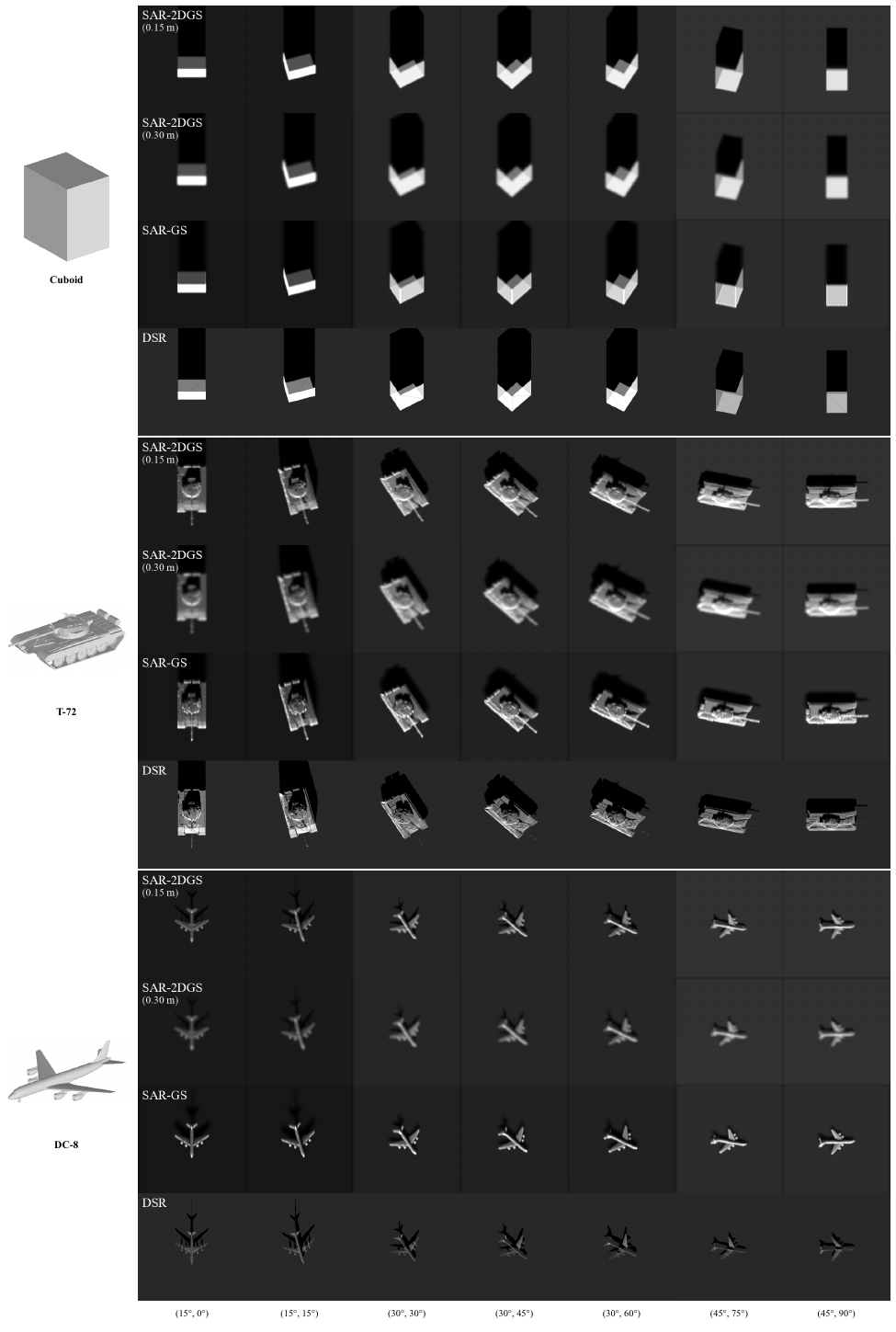}
    \caption{Multi-view forward SAR simulation comparison across three representative 3D CAD targets: Cuboid, T-72, and DC-8. Within each target block, the four rows from top to bottom display rendered SAR amplitude images from SAR-2DGS ($0.15$~m FWHM), SAR-2DGS ($0.30$~m FWHM), SAR-GS \citep{sargs2025}, and DSR \citep{fu2022dsr} across seven elevation--azimuth viewing configurations $(\theta_{\mathrm{el}}, \varphi)$ from $(15^\circ, 0^\circ)$ to $(45^\circ, 90^\circ)$.}
    \label{fig:fwd_3targets}
\end{figure*}

\subsubsection{Multi-View Forward Simulation of Complex Targets}
\label{sec:exp_fwd_multi}

To test forward rendering on more complex 3D shapes across viewing angles, we simulate multi-view SAR images for three CAD targets placed on a rough ground plane: a rectangular Cuboid, a main battle tank (T-72), and a four-engine airliner (DC-8). For each target, we generate $256 \times 256$ images ($\Delta a = \Delta r = 0.055$~m) at seven viewing angles $(\theta_{\mathrm{el}}, \varphi)$ covering three radar elevation angles $\theta_{\mathrm{el}} = 90^\circ - \theta \in \{15^\circ, 30^\circ, 45^\circ\}$ and azimuths $\varphi \in [0^\circ, 90^\circ]$: $(15^\circ, 0^\circ)$, $(15^\circ, 15^\circ)$, $(30^\circ, 30^\circ)$, $(30^\circ, 45^\circ)$, $(30^\circ, 60^\circ)$, $(45^\circ, 75^\circ)$, and $(45^\circ, 90^\circ)$. Fig.~\ref{fig:fwd_3targets} compares the images rendered by SAR-2DGS at $0.15$~m and $0.30$~m FWHM with those from SAR-GS \citep{sargs2025} and DSR \citep{fu2022dsr}.

Across the seven columns in Fig.~\ref{fig:fwd_3targets}, all methods capture the expected angle-dependent SAR geometry. At a low elevation angle of $\theta_{\mathrm{el}} = 15^\circ$ ($\theta = 75^\circ$ incidence, columns 1 and 2), the targets block the shallow radar beam and cast long dark shadows behind the cuboid walls, tank hull, and aircraft fuselage. As the elevation angle increases to $30^\circ$ and $45^\circ$ and the azimuth turns toward side view ($\varphi = 90^\circ$), the ground shadows shorten along slant range, ground clutter brightens, and strong near-range layover returns shift from the front hull and nose to the vehicle side armor, turret, and swept wings.

Comparing the four rows within each target block illustrates the imaging differences among the three renderers. DSR reproduces overall layover and shadow shapes clearly; because it projects discrete triangular facets onto mapping cells without applying a 2D band-limited PSF across facet edges, its images show polygonal intensity blocks and stepped edges on the Cuboid faces, T-72 hull, and DC-8 fuselage. SAR-GS generates much smoother intensity transitions via 3D Gaussian splatting, though thin parts such as the T-72 gun barrel at oblique angles and the DC-8 wingtips and under-wing engines appear slightly broken because its image-plane kernel depends on individual 3D Gaussian scales. By separating surface surfels from the pixel-integrated sensor PSF, SAR-2DGS at $0.15$~m FWHM preserves continuous thin structures, clear layover ridges, and sharp shadow boundaries across all three targets, while switching to $0.30$~m FWHM smoothly blurs range--azimuth details without changing target shape or brightness.

\begin{figure*}[width=\textwidth,pos=!t]
    \centering
    \includegraphics[width=\textwidth]{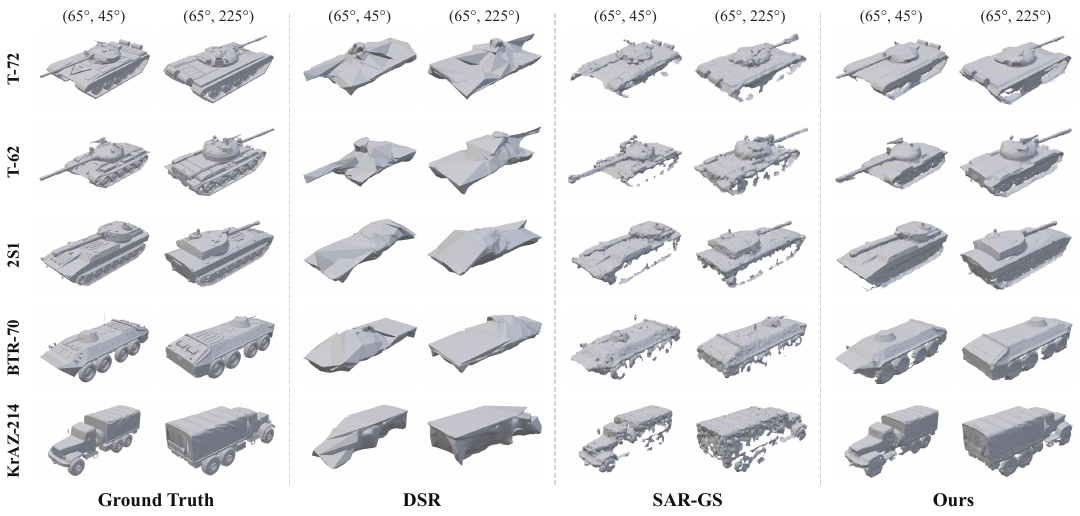}
    \caption{Visual comparison of 3D surface reconstruction across five simulated vehicle targets: T-72, T-62, 2S1, BTR-70, and KrAZ-214. For the reference CAD model (Ground Truth) and each reconstruction method (DSR \citep{fu2022dsr}, SAR-GS \citep{sargs2025}, and Ours), shaded triangle meshes are rendered from a front-quarter view $(\theta, \varphi) = (65^\circ, 45^\circ)$ and a rear-quarter view $(65^\circ, 225^\circ)$.}
    \label{fig:syn_5targets}
\end{figure*}

\subsection{3D Surface Reconstruction on Simulated Targets}
\label{sec:exp_syn}

Next, we evaluate multi-view 3D surface reconstruction on five simulated vehicle targets covering tracked and wheeled geometries: two main battle tanks (T-72 and T-62), a self-propelled howitzer (2S1), an eight-wheeled armored personnel carrier (BTR-70), and a six-wheeled cargo truck (KrAZ-214). We place each target on the ground plane $Y = 0$ at $r_0 = 1{,}000$~m and render $24$ training views across three incidence angles $\theta \in \{15^\circ, 45^\circ, 75^\circ\}$ and eight azimuth angles $\varphi \in \{0^\circ, 45^\circ, \dots, 315^\circ\}$ ($\Delta\varphi = 45^\circ$). Each training image has size $256 \times 256$ ($\Delta a = \Delta r = 0.055$~m) with $0.15$~m FWHM resolution. Starting without any CAD prior, all methods reconstruct explicit 3D triangle meshes in the same world coordinate system and are evaluated above the ground plane ($Y \ge 0$).

Fig.~\ref{fig:syn_5targets} shows the reconstructed 3D meshes from a front-quarter view $(65^\circ, 45^\circ)$ and a rear-quarter view $(65^\circ, 225^\circ)$. As a pioneering mesh-based method, DSR directly maintains a closed watertight surface and captures the coarse 3D hull proportions reliably. Because it deforms an initial spherical mesh with fixed vertex connectivity, however, shared edges resist stretching into thin parts or sharp inward steps: the gun barrels of T-72, T-62, and 2S1 are shortened or pulled into the front hull, while the wheel arches of BTR-70 and the step between the cab and rear cargo box of KrAZ-214 are bridged by flat facets. By removing fixed mesh topology, SAR-GS recovers overall vehicle proportions and protruding gun barrels much more faithfully across all five targets. Since SAR-GS optimizes 3D Gaussians as volumetric scatterers without explicit tangent-plane alignment, converting its point clouds into closed triangle meshes via Screened Poisson reconstruction leaves mild surface unevenness on flat armor decks and small gaps along weakly scattering lower side skirts on 2S1, BTR-70, and KrAZ-214. By directly optimizing oriented planar 2D surfels with depth and normal regularization followed by TSDF depth fusion, our method recovers smooth, complete surfaces together with fine local structures across both views, including straight gun barrels and rounded turrets on T-72, T-62, and 2S1, clear wheel arches on BTR-70, and the stepped cab hood and rectangular cargo box on KrAZ-214.

Table~\ref{tab:syn_5targets} lists the quantitative metrics and per-target training times. Across all five targets, our method achieves the best results on all five geometric metrics, lowering the average $\mathrm{CD}$ to $5.80$~cm compared with $8.31$~cm for SAR-GS and $19.56$~cm for DSR, while improving average $\mathrm{F1}$ to $94.79\%$ (vs.\ $87.47\%$ and $65.77\%$) and $\mathrm{NC}$ to $0.7739$ (vs.\ $0.7245$ and $0.6539$). Looking at $\mathrm{Acc}$ and $\mathrm{Comp}$ separately shows that our method improves both accuracy ($4.54$~cm vs.\ $5.58$~cm for SAR-GS) and completeness ($7.06$~cm vs.\ $11.05$~cm for SAR-GS). While volumetric 3D Gaussians tend to cluster around strong scattering centers and leave sparser coverage over low-contrast side skirts and sidewalls, planar 2D surfels spread smoothly across flat armor plates and wheel housings to form continuous tangent-aligned surfaces, reducing average $\mathrm{Comp}$ by $3.99$~cm ($36.1\%$) and raising $\mathrm{F1}$ by $7.32\%$.

In terms of runtime on the same RTX~5060 Laptop GPU, DSR finishes fastest in $3.65$~min on average owing to its compact vertex count ($642$ to $2{,}562$ vertices over $500$ epochs). SAR-GS takes $25.93$~min on average ($19.30\text{--}35.55$~min) as gradient densification grows the scene to tens of thousands of 3D Gaussians over $30{,}000$ iterations. In our method, coplanar splitting and multi-view visibility pruning keep the active surfel count compact (about $6{,}000\text{--}7{,}000$ surfels), allowing $25{,}000$ iterations plus TSDF mesh extraction (about $2.5$~s) to complete in $6.08$~min on average, running $4.3$ times faster than SAR-GS.

\input{tables/tab2_syn_5targets}

\subsection{Ablation Study}
\label{sec:exp_ablation}

To examine the role of key components and imaging parameters in SAR-2DGS, we conduct two ablation studies on the simulated T-72 target: (1)~adaptive coplanar splitting and visibility pruning, and (2)~prescribed SAR spatial resolution.

\subsubsection{Effect of Adaptive Surfel Splitting and Pruning}
\label{sec:exp_abl_adc}

\begin{figure}[width=\columnwidth,pos=!t]
    \centering
    \includegraphics[width=\columnwidth]{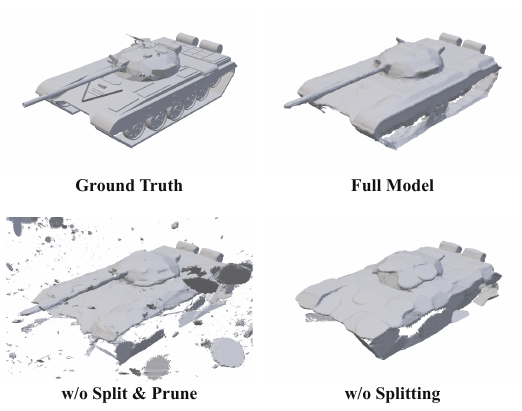}
    \caption{Visual ablation of adaptive coplanar splitting and visibility pruning on T-72 rendered at $(\theta, \varphi) = (65^\circ, 45^\circ)$.}
    \label{fig:ablation_adc}
\end{figure}

We first test the contributions of multi-view visibility pruning and coplanar major-axis splitting (Section~\ref{sec:method_inv_sim}), with visual and quantitative results (including held-out novel-view PSNR) shown in Fig.~\ref{fig:ablation_adc} and Table~\ref{tab:ablation_adc}. When we disable both operations (\emph{w/o Split \& Prune}), the optimizer updates only the initial $N_0 = 8{,}000$ hemispherical surfels without changing their count. Because surfels initialized in radar shadow regions or empty exterior space receive weak gradients without opacity resets or visibility pruning, many unused surfels remain floating around the tank hull (bottom-left of Fig.~\ref{fig:ablation_adc}). These floating surfels raise $\mathrm{CD}$ to $42.34$~cm ($\mathrm{F1} = 77.85\%$) and lower held-out novel-view PSNR to $43.99$~dB; even if we remove disconnected floaters afterward, the unsplit surfels still give $\mathrm{CD} = 8.62$~cm and $\mathrm{F1} = 87.47\%$.

When we enable opacity resets and visibility pruning while keeping splitting turned off (\emph{w/o Splitting}), all floating artifacts are removed and $\mathrm{CD}$ drops to $8.73$~cm. Without splitting high-gradient surfels into smaller ones, however, pruning leaves only $256$ large surfels to cover the entire tank. As seen in the bottom-right of Fig.~\ref{fig:ablation_adc}, this coarse set smooths out hull edges and misses the thin gun barrel, giving $\mathrm{F1} = 89.08\%$, $\mathrm{NC} = 0.7239$, and $44.01$~dB PSNR. When we combine coplanar splitting and visibility pruning (\emph{Full Model}, top-right of Fig.~\ref{fig:ablation_adc}), the model converges to $5{,}553$ surfels placed cleanly on the tank surface, recovering the straight gun barrel, rounded turret, and rear fuel drums while keeping empty space clear. As a result, $\mathrm{CD}$ improves to $5.07$~cm, $\mathrm{F1}$ reaches $97.26\%$, $\mathrm{NC}$ rises to $0.8030$, and novel-view PSNR increases by $8.61$~dB to $52.62$~dB.

\input{tables/tab3_ablation_adc}

\subsubsection{Effect of Prescribed Spatial Resolution}
\label{sec:exp_abl_res}

\begin{figure*}[width=\textwidth,pos=!t]
    \centering
    \includegraphics[width=\textwidth]{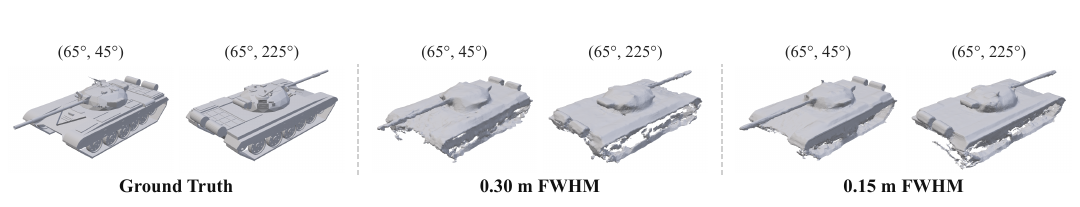}
    \caption{Visual comparison of T-72 3D surface reconstruction under prescribed SAR spatial resolutions of $0.30$~m and $0.15$~m FWHM from front-quarter $(65^\circ, 45^\circ)$ and rear-quarter $(65^\circ, 225^\circ)$ views.}
    \label{fig:ablation_res}
\end{figure*}

Next, to isolate the effect of isotropic two-axis spatial resolution ($\mathrm{FWHM}_a = \mathrm{FWHM}_r$), we synthesize a matched pair of T-72 observation sets at $0.30$~m and $0.15$~m FWHM on the same $256 \times 256$ grid ($\Delta a = \Delta r = 0.055$~m), with results shown in Fig.~\ref{fig:ablation_res} and Table~\ref{tab:ablation_res}. In each case, we calibrate $(\sigma_a, \sigma_r)$ in Eq.~\eqref{eq:psf_bin} to match the corresponding sensor resolution. At $0.30$~m FWHM, broader range--azimuth responses blend nearby scattering centers, and our model converges to $N = 3{,}653$ surfels. It still recovers the overall hull shape and gun-barrel direction reliably ($\mathrm{CD} = 5.93$~cm, $\mathrm{F1} = 94.61\%$), while smaller details such as the turret top hatch, rear fuel drums, and lower side-skirt edges appear slightly rounded or less complete ($\mathrm{Comp} = 6.46$~cm, $\mathrm{NC} = 0.7474$).

When the spatial resolution improves to $0.15$~m FWHM, sharper layover ridges and shadow edges guide finer surfel splitting ($N = 6{,}448$ active surfels). As shown on the right of Fig.~\ref{fig:ablation_res}, the reconstructed mesh shows smoother hull and turret surfaces ($\mathrm{NC}$ rising from $0.7474$ to $0.7897$), clearer rear fuel drums, and more complete lower side skirts ($\mathrm{Comp}$ dropping from $6.46$~cm to $5.19$~cm). Quantitatively, $\mathrm{CD}$ improves to $5.30$~cm, $\mathrm{F1}$ reaches $96.34\%$, and novel-view PSNR rises to $54.64$~dB.

\input{tables/tab4_ablation_res}

\subsection{3D Reconstruction on Measured MSTAR Data}
\label{sec:exp_mstar}

Finally, we test our method on real SAR measurements using a T-72 main battle tank (serial number \texttt{SN\_132}) from the public Moving and Stationary Target Acquisition and Recognition (MSTAR) dataset \citep{keydel1996mstar,ross1998mstar}. We select eight X-band ($9.60$~GHz, HH-polarized) spotlight SAR images acquired at a $17^\circ$ depression angle ($\theta \approx 73^\circ$, slant range $4{,}428\text{--}4{,}530$~m) distributed around the full azimuth circle: $\varphi \in \{11^\circ,\allowbreak 56^\circ,\allowbreak 108^\circ,\allowbreak 152^\circ,\allowbreak 184^\circ,\allowbreak 222^\circ,\allowbreak 284^\circ,\allowbreak 315^\circ\}$. Each chip has size $128 \times 128$ with pixel spacings $\Delta r = 0.202$~m and $\Delta a = 0.203$~m and $-3$~dB resolution of $0.30\text{--}0.34$~m FWHM.

\begin{figure}[width=\columnwidth,pos=!t]
    \centering
    \includegraphics[width=0.92\columnwidth]{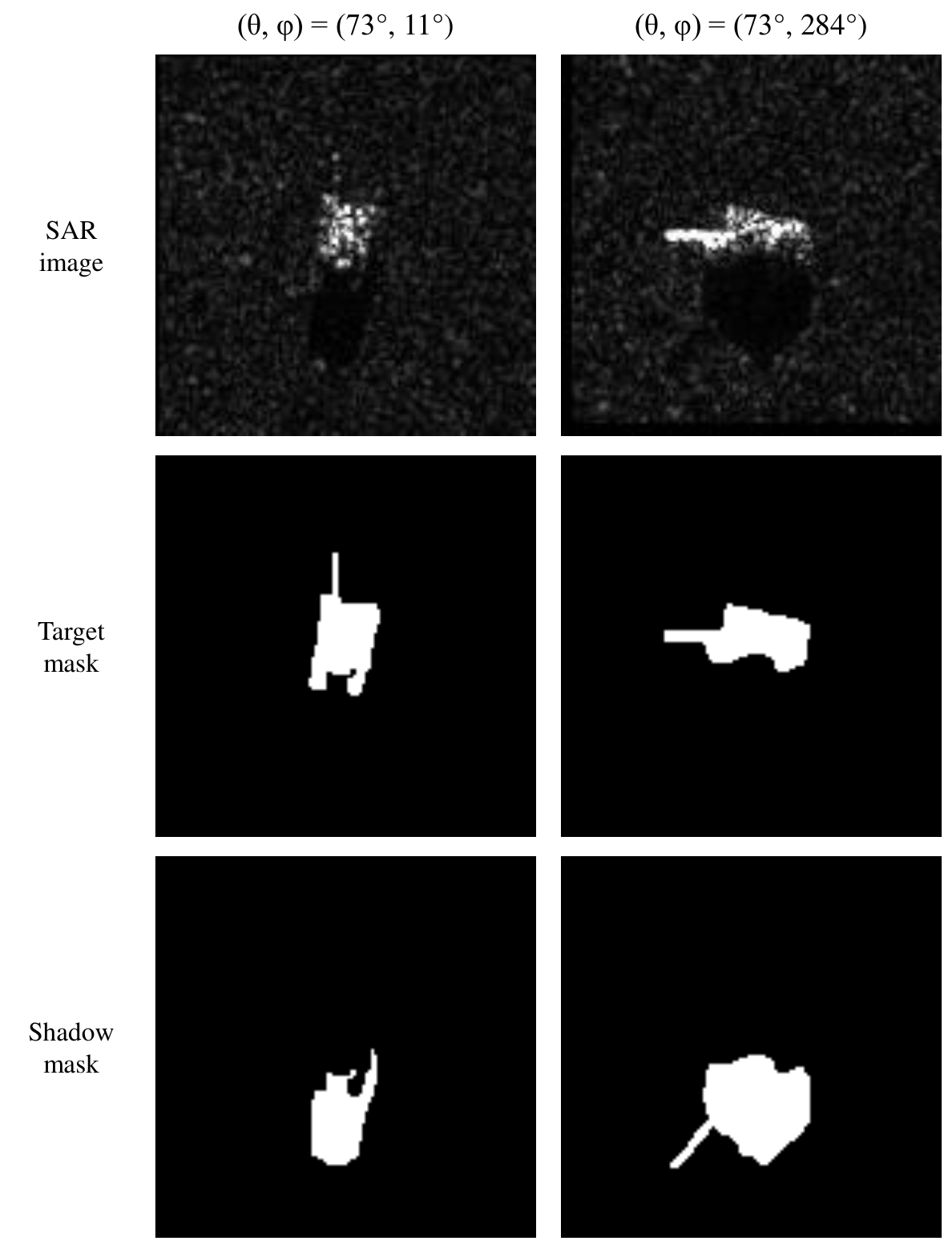}
    \caption{Measured MSTAR T-72 SAR amplitude images and corresponding binary target and shadow masks at $(\theta, \varphi) = (73^\circ, 11^\circ)$ and $(73^\circ, 284^\circ)$. White pixels denote labeled foreground regions.}
    \label{fig:mstar_seg}
\end{figure}

Unlike simulated benchmarks, the MSTAR field trials did not record 3D laser scans or CAD models of the test vehicles. Although earlier studies \citep{fu2023extension,sargs2025} used generic T-72 CAD models as approximate 3D references, we can observe directly from the measured SAR images in Fig.~\ref{fig:mstar_seg} that the gun barrel of this test tank clearly does not point straight ahead. Evaluating 3D surface distances against a standard forward-pointing CAD model would therefore introduce an obvious orientation mismatch on the turret and gun barrel. Accordingly, we evaluate reconstruction quality on MSTAR through 3D visual structure and physical dimensions, together with 2D target and shadow fitting accuracy on the measured SAR plane.

Fig.~\ref{fig:mstar_seg} shows two example MSTAR chips at $(\theta, \varphi) = (73^\circ, 11^\circ)$ and $(73^\circ, 284^\circ)$ along with their segmented target illumination and cast shadow masks (Section~\ref{sec:method_mstar}). Although the raw SAR images contain strong speckle noise and bright corner reflections, the target and shadow masks clearly capture both the off-axis gun barrel and its long ground shadow at $\theta \approx 73^\circ$. We train both Extended-DSR \citep{fu2023extension} and our method from scratch under the exact same eight-view target and shadow masks, whereas SAR-GS \citep{sargs2025} uses its amplitude-supervised pipeline with DBSCAN clutter removal and Screened Poisson meshing.

\begin{figure*}[width=\textwidth,pos=!t]
    \centering
    \includegraphics[width=0.96\textwidth]{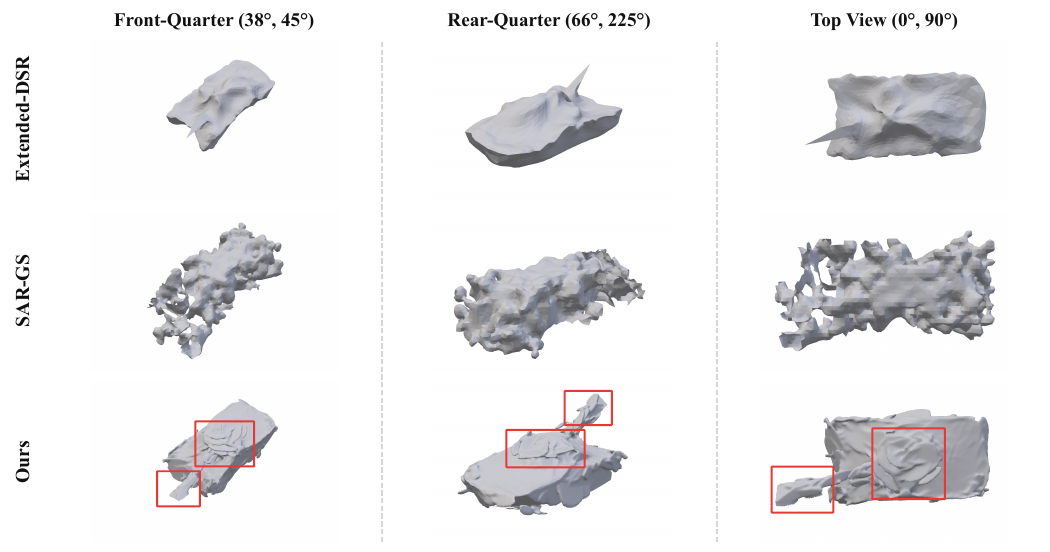}
    \caption{Visual comparison of 3D surface reconstruction on measured MSTAR T-72 data across Extended-DSR \citep{fu2023extension}, SAR-GS \citep{sargs2025}, and Ours from front-quarter $(38^\circ, 45^\circ)$, rear-quarter $(66^\circ, 225^\circ)$, and top $(0^\circ, 90^\circ)$ views. Red boxes highlight the reconstructed protruding gun barrel and circular turret.}
    \label{fig:mstar_3d}
\end{figure*}

Fig.~\ref{fig:mstar_3d} compares the reconstructed 3D meshes from front-quarter $(38^\circ, 45^\circ)$, rear-quarter $(66^\circ, 225^\circ)$, and top $(0^\circ, 90^\circ)$ views. SAR-GS is designed to recover 3D scatterer point clouds directly from amplitude images without mask annotations; under a single depression angle ($17^\circ$) and strong background clutter, converting its sparse scatterer cloud into a closed mesh via Poisson reconstruction has difficulty resolving slant-range layover ambiguity ($5.46$~m width). By incorporating ground-shadow supervision, Extended-DSR constrains the overall vehicle dimensions ($3.82$~m width and $2.48$~m height) and recovers a compact closed hull. Because it deforms a fixed-connectivity spherical mesh under smoothness regularization, however, shared vertices resist stretching into long thin parts, resulting in a flatter turret top and a shortened gun barrel ($7.72$~m length). Free of fixed mesh connectivity, our planar surfel method recovers a clean rectangular hull, a clear circular turret on the hull deck, and a continuous elevated gun barrel ($4.30$~m width, $2.71$~m height, and $9.16$~m total length, matching a field T-72M1 tank), as highlighted by the red boxes in Fig.~\ref{fig:mstar_3d}. Furthermore, all three views show that the reconstructed gun barrel turns slightly away from the forward hull axis, consistent with the true barrel direction in the radar images.

\begin{figure}[width=\columnwidth,pos=!t]
    \centering
    \includegraphics[width=0.92\columnwidth]{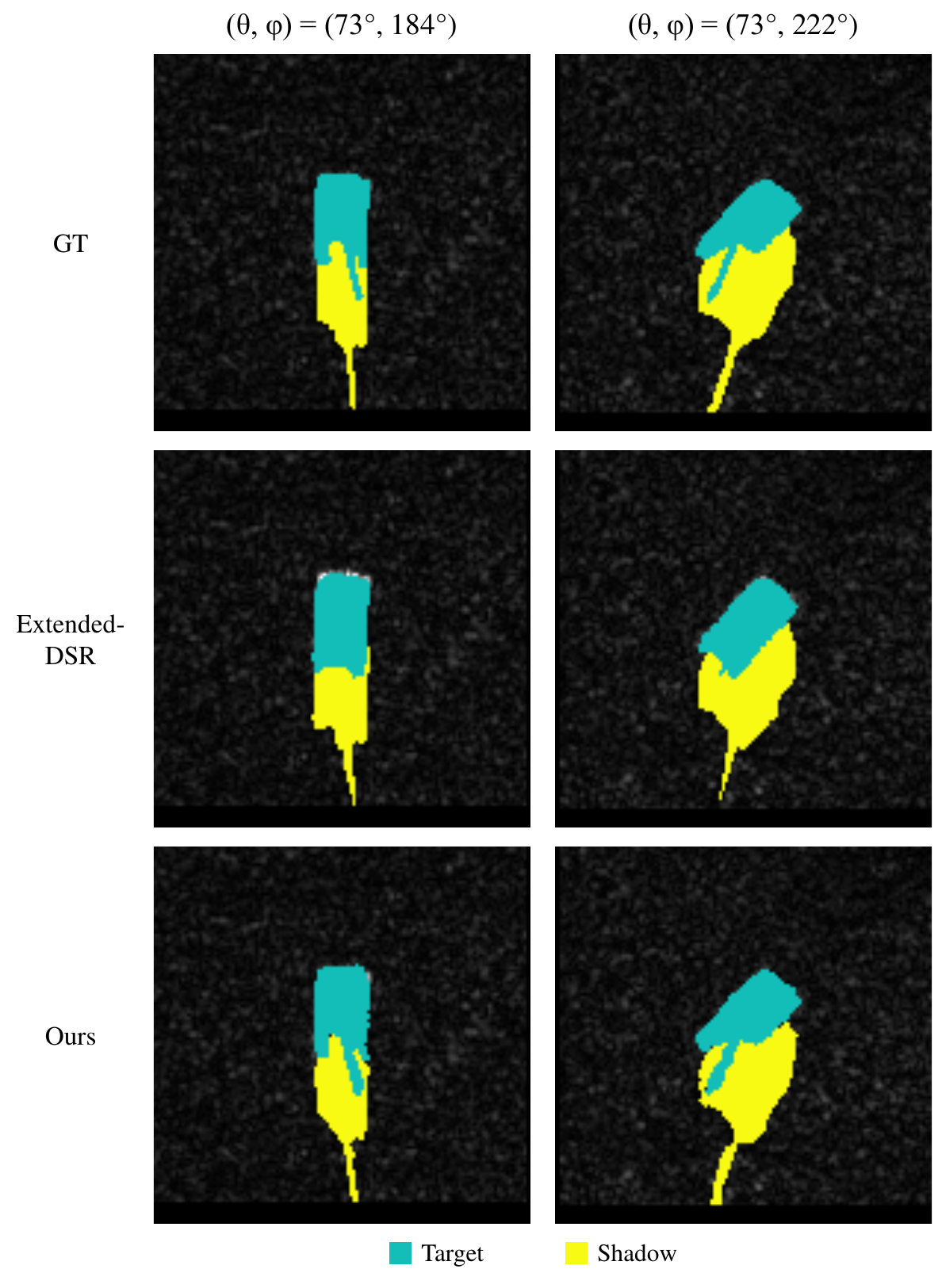}
    \caption{Target and shadow reprojection comparison on measured MSTAR views at $(\theta, \varphi) = (73^\circ, 184^\circ)$ and $(73^\circ, 222^\circ)$. Rows from top to bottom show ground-truth annotations (GT), Extended-DSR \citep{fu2023extension}, and Ours overlaid on the measured SAR images.}
    \label{fig:mstar_fit}
\end{figure}

To see how 3D representation affects 2D image fitting, we compare the reprojected target (cyan) and shadow (yellow) regions of Extended-DSR and our method against the manual annotations in Fig.~\ref{fig:mstar_fit} and Table~\ref{tab:mstar_iou}, quantified by region overlap $\mathrm{IoU}(\widehat{\mathcal{R}}, \mathcal{R}) = |\widehat{\mathcal{R}} \cap \mathcal{R}| / |\widehat{\mathcal{R}} \cup \mathcal{R}|$ between the rendered mask $\widehat{\mathcal{R}}$ and reference mask $\mathcal{R}$. In Extended-DSR, stretching one connected mesh across both the wide vehicle body and the narrow gun barrel creates tension along shared edges, pulling barrel facets back toward the body and smoothing out concave corners. As a result, at both $(73^\circ, 184^\circ)$ and $(73^\circ, 222^\circ)$ in Fig.~\ref{fig:mstar_fit}, the yellow barrel shadow rendered by Extended-DSR narrows into a short wedge that ends well before the true shadow tip ($70.61\%$ and $78.80\%$ shadow $\mathrm{IoU}$ on these two views). Because our method represents surfaces with independent 2D surfels without edge tension, surfels populate both the thin barrel and flat armor plates evenly, fitting the full length and width of the gun-barrel shadow ($85.69\%$ and $87.56\%$ shadow $\mathrm{IoU}$ on the two views) as well as the detailed target boundary. Across all eight views (Table~\ref{tab:mstar_iou}), our method reaches mean target and shadow $\mathrm{IoU}$s of $89.48\%$ and $88.99\%$ ($89.24\%$ mean $\mathrm{IoU}$), improving over Extended-DSR ($73.61\%$ and $78.35\%$) by $15.87\%$ and $10.64\%$, respectively.

\input{tables/tab5_mstar_iou}

%% file: tables/tab2_syn_5targets.tex
\begin{table*}[width=\textwidth,pos=t]
\centering
\caption{Quantitative 3D surface reconstruction comparison across five simulated vehicle targets under identical world coordinates and ground-plane clipping ($Y \ge 0$). The best result for each metric per target is highlighted in \textbf{bold}.}
\label{tab:syn_5targets}
\footnotesize
\setlength{\tabcolsep}{4.5pt}
\renewcommand{\arraystretch}{1.08}
\begin{tabular*}{\textwidth}{@{\extracolsep{\fill}}llcccccc@{}}
\toprule
Target & Method & $\mathrm{Acc}$ (cm) $\downarrow$ & $\mathrm{Comp}$ (cm) $\downarrow$ & $\mathrm{CD}$ (cm) $\downarrow$ & $\mathrm{F1}$ (\%) $\uparrow$ & $\mathrm{NC}$ $\uparrow$ & Time (min) $\downarrow$ \\
\midrule
\multirow{3}{*}{T-72}
 & DSR \citep{fu2022dsr}    & 16.70 & 13.55 & 15.12 & 72.81 & 0.6654 & \textbf{3.62} \\
 & SAR-GS \citep{sargs2025} & 5.68 & 9.74 & 7.71 & 88.57 & 0.7343 & 22.85 \\
 & Ours                     & \textbf{4.92} & \textbf{5.21} & \textbf{5.07} & \textbf{97.26} & \textbf{0.8030} & 6.00 \\
\midrule
\multirow{3}{*}{T-62}
 & DSR \citep{fu2022dsr}    & 13.64 & 15.66 & 14.65 & 77.56 & 0.6201 & \textbf{3.66} \\
 & SAR-GS \citep{sargs2025} & 5.18 & 8.92 & 7.05 & 91.25 & 0.6770 & 19.30 \\
 & Ours                     & \textbf{4.57} & \textbf{7.26} & \textbf{5.92} & \textbf{94.86} & \textbf{0.7109} & 6.08 \\
\midrule
\multirow{3}{*}{2S1}
 & DSR \citep{fu2022dsr}    & 23.57 & 34.23 & 28.90 & 50.50 & 0.6466 & \textbf{3.68} \\
 & SAR-GS \citep{sargs2025} & 5.48 & 12.40 & 8.94 & 84.52 & 0.7391 & 27.57 \\
 & Ours                     & \textbf{4.65} & \textbf{5.67} & \textbf{5.16} & \textbf{96.49} & \textbf{0.7672} & 6.14 \\
\midrule
\multirow{3}{*}{BTR-70}
 & DSR \citep{fu2022dsr}    & 16.40 & 21.69 & 19.05 & 61.42 & 0.6576 & \textbf{3.64} \\
 & SAR-GS \citep{sargs2025} & 4.84 & 12.10 & 8.47 & 86.50 & 0.7496 & 24.40 \\
 & Ours                     & \textbf{4.70} & \textbf{8.99} & \textbf{6.84} & \textbf{92.36} & \textbf{0.7960} & 6.10 \\
\midrule
\multirow{3}{*}{KrAZ-214}
 & DSR \citep{fu2022dsr}    & 14.34 & 25.83 & 20.09 & 66.56 & 0.6796 & \textbf{3.63} \\
 & SAR-GS \citep{sargs2025} & 6.70 & 12.09 & 9.39 & 86.49 & 0.7223 & 35.55 \\
 & Ours                     & \textbf{3.86} & \textbf{8.19} & \textbf{6.03} & \textbf{92.99} & \textbf{0.7924} & 6.10 \\
\midrule
\multirow{3}{*}{Average}
 & DSR \citep{fu2022dsr}    & 16.93 & 22.19 & 19.56 & 65.77 & 0.6539 & \textbf{3.65} \\
 & SAR-GS \citep{sargs2025} & 5.58 & 11.05 & 8.31 & 87.47 & 0.7245 & 25.93 \\
 & Ours                     & \textbf{4.54} & \textbf{7.06} & \textbf{5.80} & \textbf{94.79} & \textbf{0.7739} & 6.08 \\
\bottomrule
\end{tabular*}
\end{table*}

%% file: tables/tab3_ablation_adc.tex
\begin{table}[width=\columnwidth,pos=!t]
\centering
\caption{Ablation of coplanar splitting and visibility pruning on T-72 ($\mathrm{CD}$ in cm, $\mathrm{F1}$ in \%, and PSNR in dB).}
\label{tab:ablation_adc}
\footnotesize
\setlength{\tabcolsep}{4.0pt}
\renewcommand{\arraystretch}{1.12}
\begin{tabular*}{\columnwidth}{@{\extracolsep{\fill}}cccccc@{}}
\toprule
Splitting & Pruning & $\mathrm{CD}$ $\downarrow$ & $\mathrm{F1}$ $\uparrow$ & $\mathrm{NC}$ $\uparrow$ & PSNR $\uparrow$ \\
\midrule
-- & -- & 42.34 & 77.85 & 0.6979 & 43.99 \\
-- & $\checkmark$ & 8.73 & 89.08 & 0.7239 & 44.01 \\
$\checkmark$ & $\checkmark$ & \textbf{5.07} & \textbf{97.26} & \textbf{0.8030} & \textbf{52.62} \\
\bottomrule
\end{tabular*}
\end{table}

%% file: tables/tab4_ablation_res.tex
\begin{table}[width=\columnwidth,pos=!t]
\centering
\caption{Ablation of prescribed spatial resolution on T-72 ($\mathrm{CD}$ in cm, $\mathrm{F1}$ in \%, and PSNR in dB).}
\label{tab:ablation_res}
\footnotesize
\setlength{\tabcolsep}{4.5pt}
\renewcommand{\arraystretch}{1.12}
\begin{tabular*}{\columnwidth}{@{\extracolsep{\fill}}cccccc@{}}
\toprule
FWHM (m) & $N$ & $\mathrm{CD}$ $\downarrow$ & $\mathrm{F1}$ $\uparrow$ & $\mathrm{NC}$ $\uparrow$ & PSNR $\uparrow$ \\
\midrule
0.30 & 3,653 & 5.93 & 94.61 & 0.7474 & 53.37 \\
0.15 & 6,448 & \textbf{5.30} & \textbf{96.34} & \textbf{0.7897} & \textbf{54.64} \\
\bottomrule
\end{tabular*}
\end{table}

%% file: tables/tab5_mstar_iou.tex
\begin{table}[width=\columnwidth,pos=!t]
\centering
\caption{Quantitative 2D region fitting comparison with Extended-DSR \citep{fu2023extension} on measured MSTAR T-72 views ($\mathrm{IoU}$ in \%).}
\label{tab:mstar_iou}
\footnotesize
\setlength{\tabcolsep}{5.0pt}
\renewcommand{\arraystretch}{1.12}
\begin{tabular*}{\columnwidth}{@{\extracolsep{\fill}}lccc@{}}
\toprule
Method & Target $\uparrow$ & Shadow $\uparrow$ & Mean $\uparrow$ \\
\midrule
Extended-DSR & 73.61 & 78.35 & 75.98 \\
Ours & \textbf{89.48} & \textbf{88.99} & \textbf{89.24} \\
\bottomrule
\end{tabular*}
\end{table}

%% file: sections/05_discussion.tex

\section{Discussion}
\label{sec:discussion}

\subsection{Representational Trade-Offs in Differentiable SAR Reconstruction}
\label{sec:disc_paradigm}

Our simulated and measured MSTAR experiments illustrate the complementary strengths and trade-offs among explicit 3D representations in differentiable SAR rendering. Pioneering template-mesh methods such as DSR and Extended-DSR \citep{fu2022dsr,fu2023extension} maintain a closed watertight surface throughout training, which naturally avoids isolated floaters under sparse views and achieves fast convergence. At the same time, fixed vertex connectivity and mesh smoothing create edge tension across sharp structural changes, tending to bridge over recessed steps (such as the wheel arches of BTR-70 and the cab-to-bed step of KrAZ-214) and shorten slender parts (such as the MSTAR T-72 gun barrel and its cast shadow). Volumetric 3D Gaussian splatting methods such as SAR-GS \citep{sargs2025,liu2026sar3dgs} remove fixed mesh topology and offer strong flexibility for 3D scatterer recovery and novel-view synthesis. Because volumetric 3D ellipsoids do not define a single tangent plane across viewing angles and concentrate mainly around strong scattering centers, however, converting their point clouds into closed triangle meshes via Screened Poisson reconstruction can leave mild surface unevenness on flat roofs and small gaps on weakly scattering side skirts, while optimizing tens of thousands of 3D Gaussians increases training time ($25.93$~min on average).

By using oriented planar 2D Gaussian surfels, SAR-2DGS separates optimization primitives from final mesh triangulation. During training, zero-thickness planar disks move, rotate, and split freely along slender or stepped vehicle structures without edge tension, while visibility pruning removes unused floaters and keeps the active surfel count compact ($6.08$~min average runtime). At output, multi-view orthographic TSDF fusion combines the aligned surfel depth maps into a smooth, closed triangle mesh. Meanwhile, modeling radar spatial resolution $(\mathrm{FWHM}_a, \mathrm{FWHM}_r)$ through an analytic pixel-integrated PSF separates sensor impulse broadening from surfel size and pixel spacing, preserving total scattering intensity in forward simulation and supporting consistent 3D reconstruction across resolutions.

\subsection{Limitations}
\label{sec:disc_limits}

Despite the above advantages, our current framework still involves several practical trade-offs and implementation limitations that can be addressed in future extensions:
\begin{enumerate}
    \item \emph{General-purpose PyTorch implementation without custom CUDA kernels}: Although SAR-2DGS already completes 3D reconstruction in $6.08$~min on average ($4.3$ times faster than SAR-GS) owing to a compact active surfel set, both parallel ray--surfel intersection and separable error-function PSF integration are currently implemented purely with general-purpose PyTorch tensor operations. Developing fused, tile-based CUDA ray--surfel mapping kernels can substantially reduce memory traffic and further shorten per-target training and rendering time.
    \item \emph{Trade-off between first-order scattering stability and multi-bounce reflections}: Formulating forward rendering in the first-order non-coherent intensity domain keeps gradient optimization well-conditioned and efficient across continuous vehicle surfaces, at the trade-off of not explicitly separating double- or triple-bounce dihedral returns (e.g., along turret--hull junctions). Notably, because our forward energy accumulation is built upon parallel radar-ray projection rather than discrete facet projection, and every planar surfel carries an analytic tangent plane and unit normal $\bm{n}_i$, our ray--surfel architecture provides a convenient geometric foundation for introducing multi-bounce ray tracing \citep{auer2010raytracing,lin2024multipath,wei2026sardrt} on targets with strong corner reflections.
    \item \emph{Multi-view SAR data scarcity and single-elevation acquisition constraints}: Like existing optimization-based differentiable SAR renderers \citep{fu2022dsr,fu2023extension,sargs2025}, resolving slant-range height ambiguities benefits from multi-azimuth or multi-elevation diversity. In operational airborne or spaceborne missions, passes over non-cooperative targets are often restricted to a single depression angle or a narrow azimuth sector, where strong background clutter still requires target--shadow region cues, and public multi-view SAR benchmarks with paired 3D ground truth remain scarce. Coupling differentiable surfel rendering with automated SAR segmentation priors or feed-forward 3D shape initializers will further broaden applicability under sparse field acquisitions.
\end{enumerate}

%% file: sections/06_conclusion.tex

\section{Conclusion}
\label{sec:conclusion}

In this paper, we presented SAR-2DGS, a differentiable SAR rendering and explicit 3D surface reconstruction framework built upon oriented planar 2D Gaussian surfels. By modeling target surfaces as locally planar scattering facets and formulating exact parallel radar-ray--surfel intersection within dual-plane MPA geometry, our renderer captures foreshortening, iso-range layover superposition, and microwave shadow occlusion without fixed mesh connectivity. At the same time, an analytic pixel-integrated two-axis Gaussian PSF decouples physical azimuth--slant-range spatial resolution from surfel scale and pixel spacing. Coupled with coverage-detached geometric regularization, opacity--scattering priors, adaptive coplanar splitting and visibility pruning, and orthographic TSDF depth fusion, closed 3D triangle meshes are reconstructed directly from multi-view SAR observations without CAD priors.

Forward rendering tests on canonical cuboids and complex CAD targets (Cuboid, T-72, and DC-8) confirmed close agreement with analytical MPA scattering steps, clean shadow suppression, and consistent resolution control at $0.15$~m and $0.30$~m FWHM. Across five simulated vehicle targets (T-72, T-62, 2S1, BTR-70, and KrAZ-214), SAR-2DGS reduced the average Chamfer distance by $70.3\%$ over DSR and $30.2\%$ over SAR-GS (to $5.80$~cm), raised average surface $\mathrm{F1}$ to $94.79\%$ and normal consistency to $0.7739$, and finished reconstruction in $6.08$~min on average ($4.3$ times faster than SAR-GS). Ablation studies further verified the effectiveness of coplanar splitting, visibility pruning, and higher spatial resolution. On measured MSTAR T-72 images, SAR-2DGS improved eight-view mean target and shadow $\mathrm{IoU}$s by $15.87\%$ and $10.64\%$ over Extended-DSR (to $89.48\%$ and $88.99\%$) and recovered a clearer rectangular hull, circular turret, and off-axis protruding gun barrel.